\documentclass[letterpaper]{article} 
\usepackage{aaai2027}  
\usepackage[hyphens]{url}  
\usepackage{graphicx} 
\usepackage{natbib}  
\usepackage{caption} 
\usepackage{algorithm}
\usepackage{algorithmic}

\usepackage[caption=false,font=scriptsize,labelfont=sf,textfont=sf]{subfig}
\usepackage{amsmath,amssymb,amsthm}
\newtheorem{theorem}{Theorem}
\newtheorem{corollary}{Corollary}
\newtheorem{definition}{Definition}
\newtheorem{assumption}{Assumption}
\newtheorem{proposition}{Proposition}
\newtheorem{remark}{Remark}

\usepackage{threeparttable}
\usepackage{multirow}
\usepackage{subcaption}

\usepackage{newfloat}
\usepackage{listings}
\DeclareCaptionStyle{ruled}{labelfont=normalfont,labelsep=colon,strut=off} 
\floatstyle{ruled}
\newfloat{listing}{tb}{lst}{}
\floatname{listing}{Listing}

\usepackage{booktabs}

\title{Convergence-Aware Temporal Exit for Efficient Spiking Neural Network Inference}
\author{
    Yongqi Ding,
    Rui Zhang,
    Hanpu Deng,
    Lin Zuo\thanks{Corresponding author: Lin Zuo.}
}
\affiliations{
    School of Information and Software Engineering\\ University of Electronic Science and Technology of China\\
    \{yqding,ruizhang,hpdeng\}@std.uestc.edu.cn,linzuo@uestc.edu.cn
}

\begin{document}

\maketitle

\begin{abstract}
Spiking Neural Networks (SNNs) have long been plagued by inefficiency in multi-timestep iterative inference. Existing early exit methods rely solely on spatial metrics and ignore spike temporal dynamics, resulting in suboptimal efficiency-performance trade-offs due to redundant confidence accumulation and prediction drift. In this paper, we establish the asymptotic stability of SNN’s predicted outputs, and show that temporal prediction consistency can serve as a quantitative stable convergence metric. Based on this insight, we construct a spatio-temporal joint metric that integrates multi-step temporal prediction consistency with instantaneous spatial confidence, enabling immediate exit upon stable convergence to eliminate temporal redundancy. Furthermore, we relax the rigid constraint of multi-timestep consistency to a convergence-aware dynamic threshold across timesteps, thereby proposing the Convergence-Aware Temporal Exit (CATE) framework as a generalized confidence-based early exit paradigm, with the standard fixed confidence threshold serving as a special case. Extensive experiments across various foundational SNNs in 1D, 2D, and 3D benchmarks validated the effectiveness and generality of the proposed CATE framework. Notably, on CIFAR10-DVS, CATE reduces average inference timesteps and energy consumption by 67.6\% and 66.07\% respectively, achieving 86.8\% accuracy with only 3.24 timesteps and even outperforming full-timestep inference by mitigating prediction drift.
\end{abstract}

\section{Introduction}

Unlike traditional artificial neural networks (ANNs), which use activation functions such as ReLU and sigmoid to transmit continuous floating-point values, spiking neural networks (SNNs) generate discrete binary spikes via spiking neurons across timesteps~\cite{SDTV3}. This allows for ultra-low power consumption when SNNs are deployed on neuromorphic chips~\cite{yao2024spike,li2025deterministic}. Furthermore, SNNs can capture underlying temporal patterns hidden within data due to the temporal dynamics of spiking neurons, thereby exhibiting exceptional potential in a variety of spatio-temporal tasks~\cite{kim2023exploring,sun2026spikeocc,wang2026robust}.

\begin{figure*}[t]
\centering
\subfloat[VGGSNN on CIFAR10-DVS]
	{
	\includegraphics[width=0.495\textwidth]{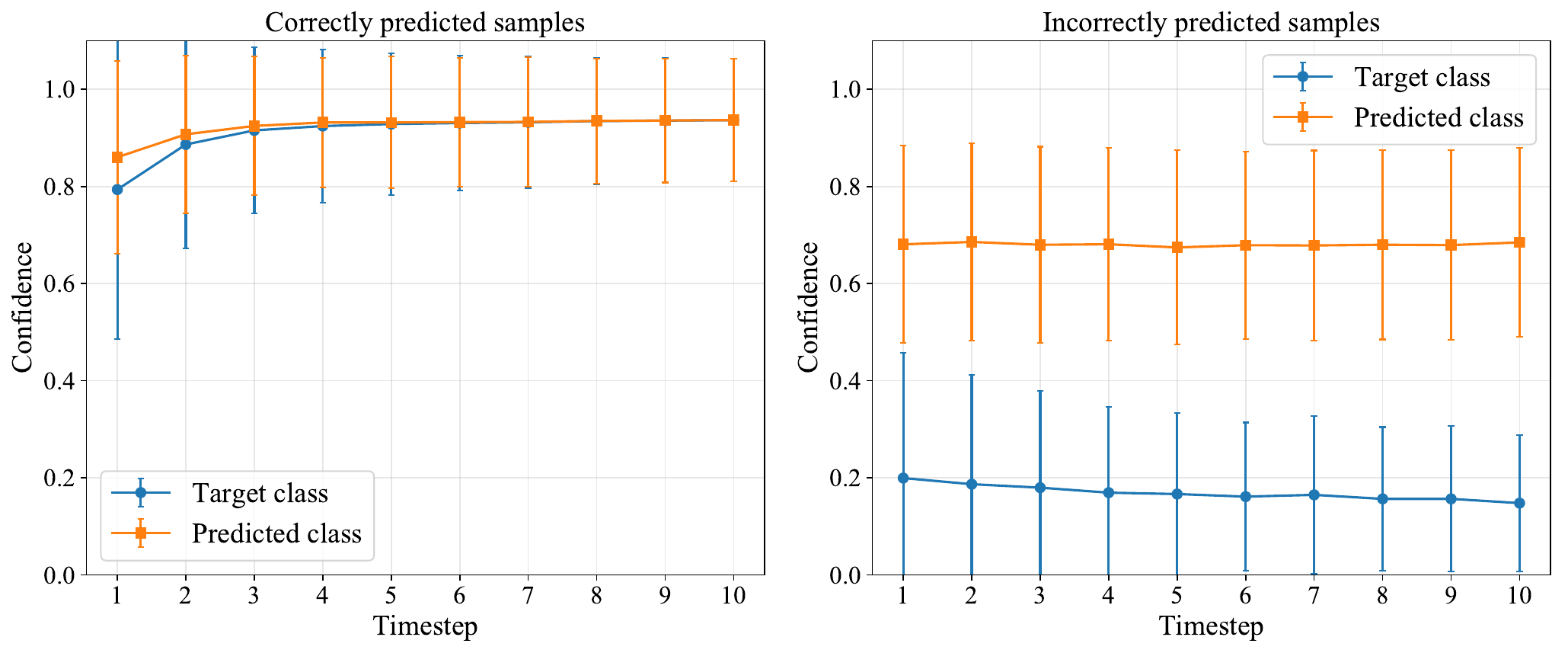}\hspace{-2mm}
	}
\subfloat[QKFormer on CIFAR10-DVS]
	{
	\includegraphics[width=0.495\textwidth]{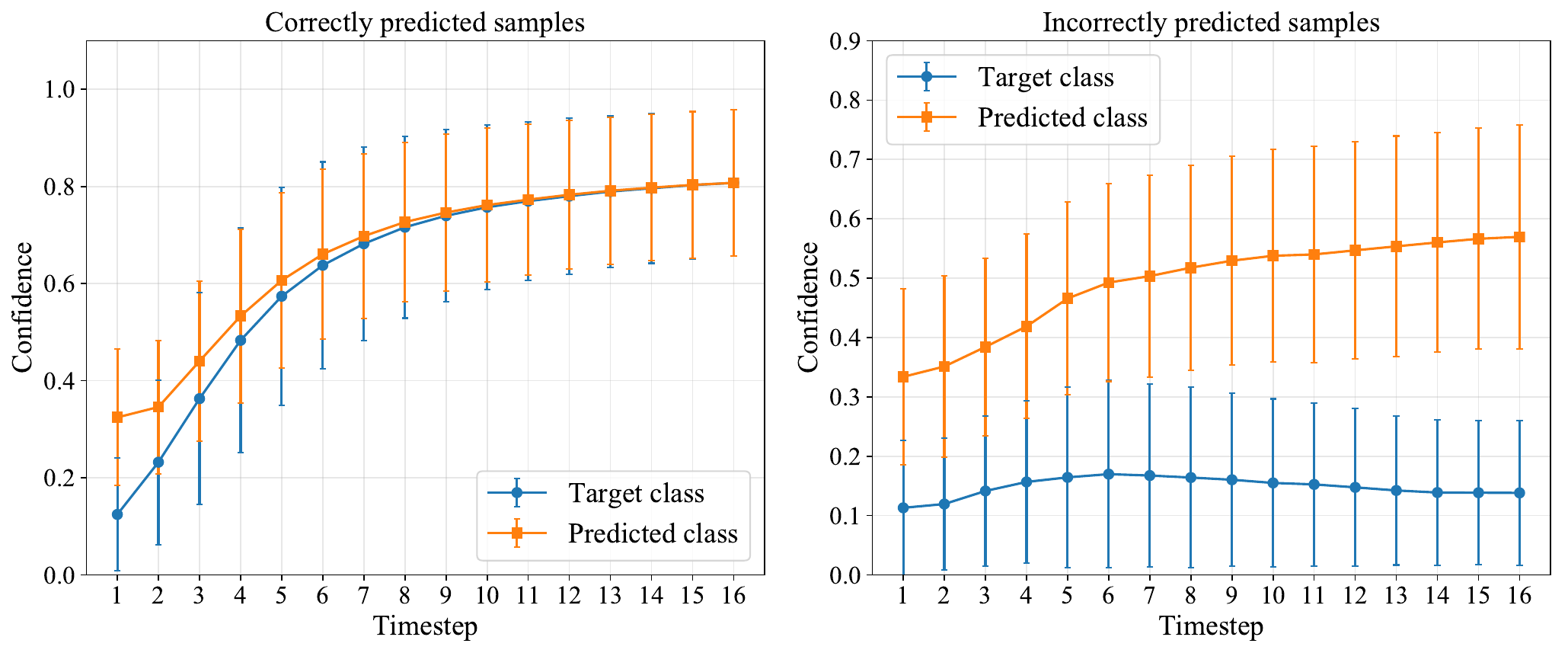}
	}
\\
\vskip -0.15in
\subfloat[QKFormer on DVS-Gesture]
	{
	\includegraphics[width=0.495\textwidth]{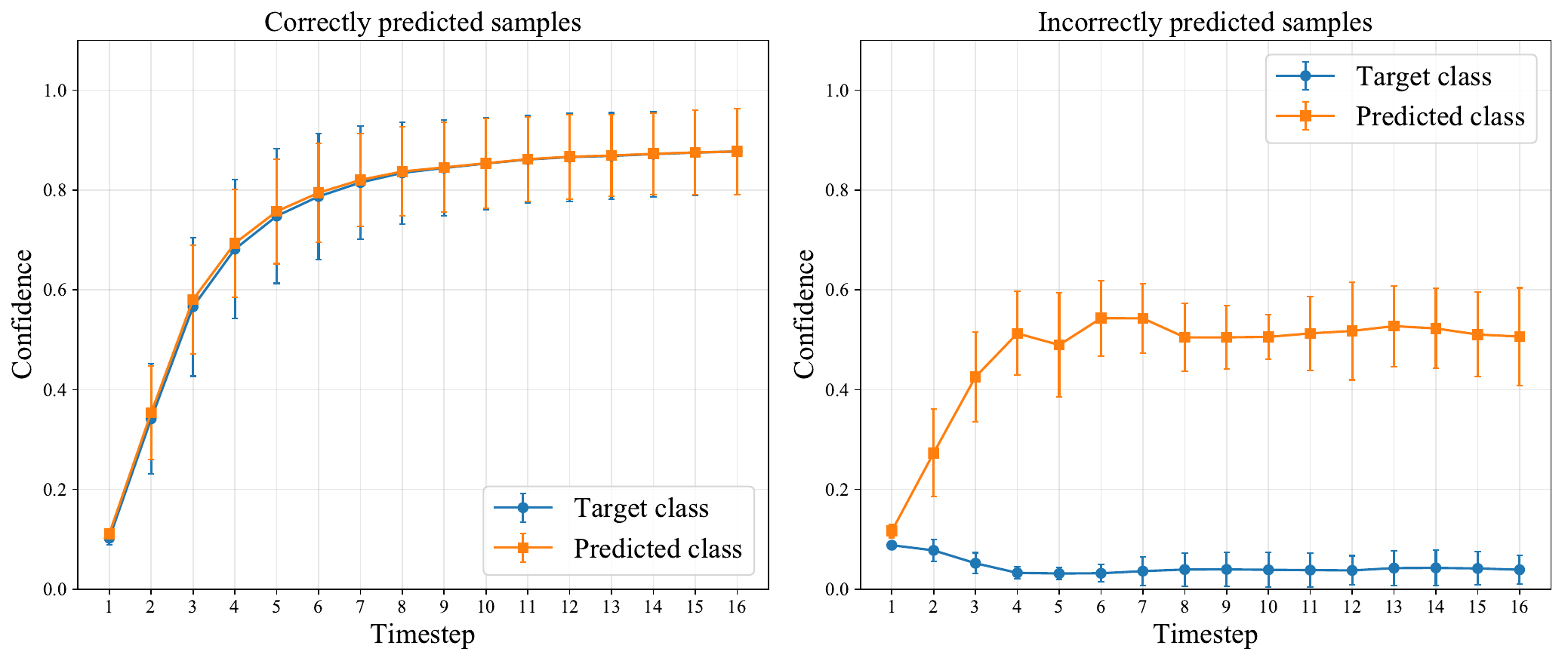}\hspace{-2mm}
	}
\subfloat[MaxFormer on ImageNet]
	{
	\includegraphics[width=0.495\textwidth]{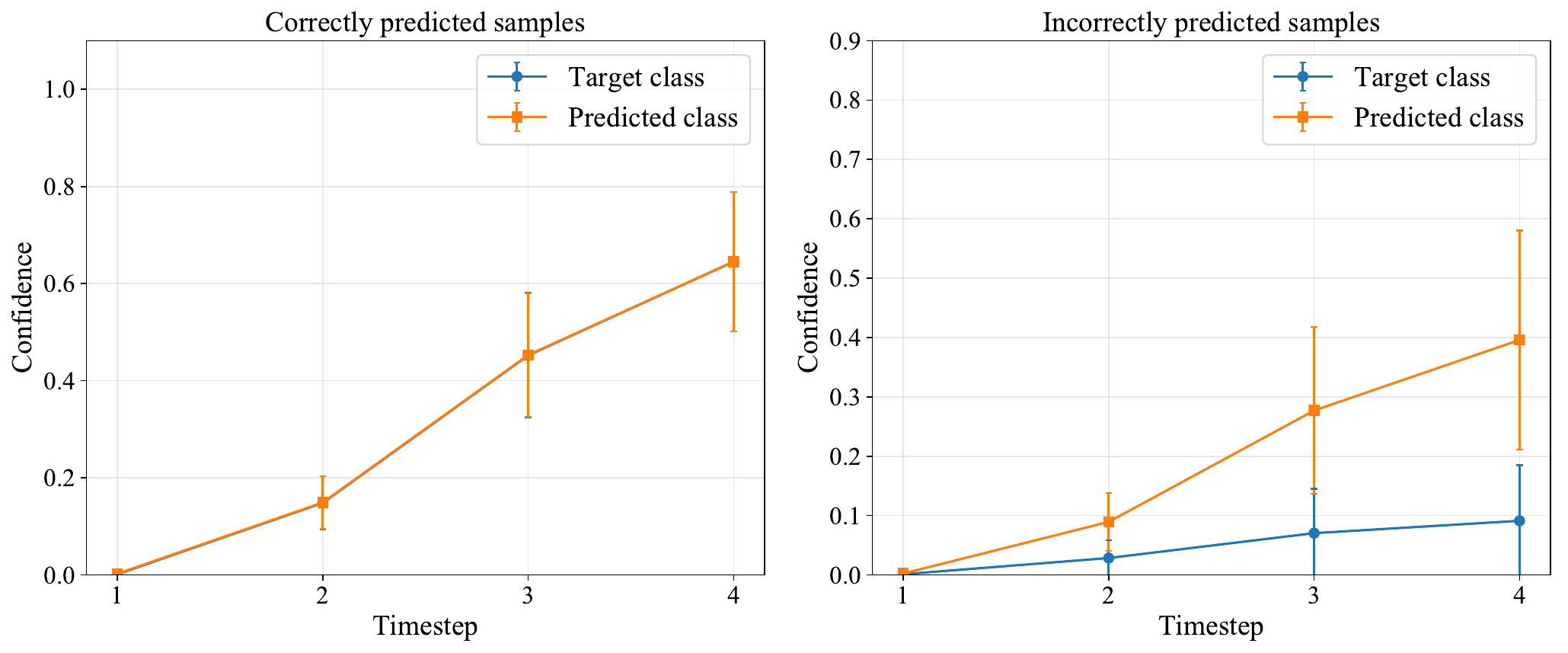}
	}
\vskip -0.12in
\caption{Changes in the SNN's confidence regarding the predicted and target classes for correct and incorrect predictions. The standard early exit confidence threshold aligns with high-confidence correct predictions to ensure accuracy, thereby necessitating that incorrect predictions with significantly lower confidence undergo redundant confidence accumulation before exiting.}
\label{fig1_conf}
\vskip -0.25in
\end{figure*}

Given the low power consumption and temporal characteristics of SNN, existing research has focused on optimizing training strategies~\cite{SLT,SSNN,guo2026parameter}, designing model architectures~\cite{QKFormer,MaxFormer,wang2025spiking}, and expanding their range of applications~\cite{MRASNN,Spikcommander,sun2026spikingmot,lu2026spiking}. However, the inference efficiency of trained foundational SNNs has received little attention. While the dynamics of spiking neurons give them the ability to capture temporal patterns, SNNs must iterate through multiple timesteps to produce a final prediction~\cite{STBP}. This exposes SNNs to severe multi-timestep inference redundancy, which directly compromises prediction latency and computational energy consumption~\cite{SSNN}. In particular, reducing unnecessary inference overhead while maintaining performance has become an indispensable challenge, given the ever-increasing scale of SNN models and complexity of tasks~\cite{SDTV3,NEURIPS2025_9316cfcb}.

Previous research has introduced early exit inference into the temporal dimension of SNNs to reduce unnecessary inference timesteps~\cite{Li_2023_ICCV,SEENN,10247869}. The inference timestep for simple samples is reduced by evaluating the confidence or information entropy of the SNN's output at each timestep and halting subsequent computations once these values exceed a specified threshold. However, focusing solely on the instantaneous spatial state while ignoring the inherent temporal dynamics of SNNs still incurs redundant confidence accumulation and prediction drift, resulting in a suboptimal balance between efficiency and performance. For example, Fig.~\ref{fig1_conf} shows that the confidence is significantly lower for misclassified samples than for correctly predicted ones in multiple foundational SNNs. To ensure accuracy, early exit thresholds typically align with the high confidence of correct predictions. This causes misclassified samples to undergo a redundant confidence accumulation process and affects efficiency. Furthermore, prediction drift can cause SNNs to deteriorate from initially correct predictions into incorrect final results (Fig.~\ref{fig:gain_samples}). This means that an inappropriate exit time compromises accuracy. Therefore, how to comprehensively incorporate the spatio-temporal properties of SNNs to achieve optimal early exit efficiency and performance remains unresolved.

In this paper, we first analyze the temporal dynamics of SNNs by modeling their cumulative output as a Markov process. Furthermore, we reveal the relationship between the number of consecutive consistent prediction timesteps and prediction stability, which can thus serve as a quantitative approximation of the stable convergence state. Building on this insight, we propose the training-free Convergence-Aware Temporal Exit (CATE) framework, which comprehensively evaluates multi-timestep temporal convergence and instantaneous spatial states through the spatio-temporal joint metric for optimal early exit efficiency and performance. Furthermore, we relax the hard constraint on multi-step consistency and enhance the exit flexibility across timesteps through a convergence-aware dynamic threshold. This establishes CATE as a generalized, confidence-based early exit paradigm, with the standard fixed-confidence exit mechanism serving as a special case.

Extensive experiments and analyses of various foundational SNNs on 1D, 2D, and 3D benchmarks have validated the effectiveness and versatility of CATE as a training-free inference optimization framework. CATE not only significantly reduces the inference timestep but also alleviates the prediction drift problem—and even yields performance gains—by exiting immediately after the SNN begins to converge. The contributions of this work can be summarized as follows:
\begin{itemize}
    \item We establish the Markov dynamics of the cumulative SNN output and the asymptotic stability of its induced predictions, and show that temporal prediction consistency can quantitatively approximate the convergence state.
    \item We propose the CATE framework, which comprehensively evaluates exit conditions using a spatio-temporal joint metric and relaxes them with the convergence-aware dynamic threshold to achieve optimal early exit efficiency and performance for SNNs.
    \item Extensive experiments and analyses on 1D, 2D, and 3D tasks across various foundational SNNs have validated the efficiency and performance advantages of CATE. On CIFAR10-DVS, CATE achieves performance gains while reducing the timestep and energy consumption by 67.6\% and 66.07\%, respectively.
\end{itemize}

\section{Related Work}

\textbf{Spiking Neural Networks} are third-generation neural networks that transmit information using discrete spike signals instead of floating-point values~\cite{MAASS19971659}. This enables them to consume less hardware power than ANNs~\cite{yao2024spike,yang2024vision}. Previous studies have focused on designing spike-driven architectures~\cite{QKFormer,SDTV3}, improving spiking neurons~\cite{PSN,CLIF,lai2026stabilizing}, and developing training algorithms~\cite{SLT,StableSpike,yan2026advancing} to boost the performance of SNNs. These advances have enabled modern SNNs to match or even surpass ANNs in certain spatio-temporal tasks. However, the growing complexity has resulted in heavier inference overhead. In particular, their multi-timestep temporal dynamics lead to significant timestep redundancy~\cite{SDTV3,Li_2023_ICCV}. This redundancy causes unnecessary latency and energy consumption. Therefore, optimizing the inference efficiency of well-trained SNNs while maintaining performance has emerged as an inevitable challenge.

\textbf{Early Exit Inference} aims to stop inferencing on simple samples as early as possible to minimize computational overhead and maintain performance~\cite{BranchyNet,NEURIPS2025_f92ad7a7}. Early exit typically occurs primarily in the spatial dimension and is inserted into the hidden layers of ANNs~\cite{li2023predictive,he2025cosee}. In video tasks, early exit is extended to the temporal dimension as well~\cite{Ghodrati_2021_CVPR}. Early exit has also been incorporated into SNNs to reduce the timesteps for simple samples~\cite{Li_2023_ICCV,SEENN,10247869}. However, existing methods rely solely on spatial metrics such as confidence or entropy to determine when to exit. This practice ignores the inherent temporal properties of SNNs, resulting in redundant confidence accumulation and prediction drift. To this end, the CATE framework comprehensively incorporates the spatio-temporal properties of SNNs to further enhance inference efficiency and performance, thereby enabling training-free optimization of well-trained foundational SNNs.

\section{Convergence-Aware Temporal Exit}

\subsection{Background and Motivation}
The fundamental difference between SNNs and ANNs lies in the generation of binary spike sequences across timesteps by spiking neurons. For $T$ total timesteps, a spiking neuron undergoes three states—charging, firing, and resetting—within a single timestep $1\le t \le T$ before iterating to the next timestep. During charging, a spiking neuron receives spike signals $I$ from presynaptic neurons that are incorporated into its membrane potential $H$. When the membrane potential reaches the firing threshold $\vartheta$, the neuron generates a spike signal $S=1$. Finally, the spike information is subtracted to reset the membrane potential. For the most commonly used leaky integrate-and-fire (LIF) neuron~\cite{STBP}, its three states can be formulated as follows:
\begin{equation}
H_{i,t}^{l}=(1-\frac{1}{\tau}) H_{i,t-1}^{l}+I_{i,t}^{l},
\label{eq1}
\end{equation}
\begin{equation}
S_{i,t}^{l} = \left\{
\begin{array}{cl}
1,\quad H_{i,t}^{l} \ge \vartheta \\
0,\quad H_{i,t}^{l} < \vartheta \\
\end{array},
\right.
\label{eq2}
\end{equation}
\begin{equation}
H_{i,t}^{l} = H_{i,t}^{l}-S_{i,t}^{l}\vartheta,
\label{eq3}
\end{equation}
where $\tau=2.0$ controls the degree of membrane potential leakage when no input is received; the superscript $l$ and subscript $i$ denote the layer and neuron indices, respectively.

Let $f(\cdot)$ denote an SNN model of arbitrary architecture. Given a $C$-classification task and input sample $x$, $o_t(x)=f(x)\in\mathbb{R}^{C}$ is the SNN's instantaneous output at timestep $t$, and $O_T(x)=\frac{1}{T}\sum_{t=1}^To_t(x)$ is its cumulative (running-average) output over $T$ timesteps. Notably, an SNN must process all $T$ timesteps to make a final prediction. Both the inference latency and energy consumption of an SNN increase approximately linearly with the number of timesteps. For simple samples, it is unnecessary to run $T$ timesteps because SNNs can often produce accurate enough predictions within the first $T^\star$ timesteps. Therefore, the goal of early exit is to identify the minimum exit timestep, $T^\star$, for each sample $x$ such that the cumulative output over the first $T^\star$ timesteps maximizes the preservation of the SNN’s performance:
\begin{equation}
\begin{aligned}
\min_{T^\star(\cdot)} & \mathbb{E}_{x \sim \mathcal{X}}\left[T^\star(x)\right] \\
\text { s.t. } & \mathbb{E}_{x \sim \mathcal{X}}\left[\mathbb{I}\left(\arg\max O_{T}(x) \ne \arg\max O_{T^\star}(x) \right)\right] \le \delta,
\end{aligned}
\end{equation}
where $\mathcal{X}$ denotes the input distribution and $\delta$ specifies the acceptable probability of disagreement with the full-timestep prediction.

\subsection{Spatio-Temporal Joint Metric}

Previous studies~\cite{Li_2023_ICCV,SEENN} have introduced early exit into SNNs by using confidence as a metric at each timestep. Once the confidence of the SNN at timestep $t$ reaches the exit threshold, the calculation for subsequent timesteps is halted. However, confidence captures only an instantaneous spatial state without temporal dynamics. As shown in Fig.~\ref{fig1_conf}, the early exit threshold typically aligns with high-confidence correctly predicted samples to ensure accuracy. This causes incorrectly predicted samples to accumulate redundant confidence before exiting. Furthermore, delayed exits are subject to prediction drift, which causes an initially correct decision to be overturned by subsequent incorrect predictions. Therefore, the exit time should incorporate both the temporal convergence state and the instantaneous spatial state of the SNN to achieve an optimal balance between efficiency and performance.

In this paper, we show that temporal prediction consistency can reflect the convergence state of SNNs. Let $s_t=\arg\max_c O_{t,c}(x)$ denote the predicted class at timestep $t$, with a fixed tie-breaking rule. We define $\mathrm{Con}_K(t)$ as the event $s_{t-K+1}=\cdots=s_t$ and $\mathrm{Abs}_t$ as the event that all predictions from timestep $t$ onward agree with the limiting class $c^\star$. We denote the stabilization probability by $\pi_t=P(\mathrm{Abs}_t)$. The following assumptions, propositions, and theorems can be derived (please refer to the \textbf{Supplementary Material} for detailed justifications):

\begin{assumption}[Stationary bounded increments]
\label{ass:increments}
For a fixed input $x$, the instantaneous output can be decomposed as
$o_t(x)=\boldsymbol{\mu}(x)+\boldsymbol{\xi}_t$, where $\boldsymbol{\mu}(x)=\mathbb{E}[o_t(x)\mid x]$ is time-invariant, and the residuals $\boldsymbol{\xi}_t$ are conditionally independent given $x$, with $\mathbb{E}[\boldsymbol{\xi}_t\mid x]=0$ and $\|\boldsymbol{\xi}_t\|_\infty\le M$.
\end{assumption}
Assumption~\ref{ass:increments} provides a tractable analytical model in which the instantaneous outputs of an SNN fluctuate around a stable mean. The boundedness condition is motivated by binary spike activities and finite readout weights. Conditional independence simplifies the analysis of temporal dynamics. In practical SNNs, neuronal memory and time-varying inputs may introduce temporal dependencies. As discussed in the \textbf{Supplementary Material}, the prediction stability result can be extended to bounded martingale-difference residuals under appropriate conditions.

\begin{figure*}[t]
\centering
\subfloat[VGGSNN on CIFAR10-DVS]
	{
	\includegraphics[width=0.25\textwidth]{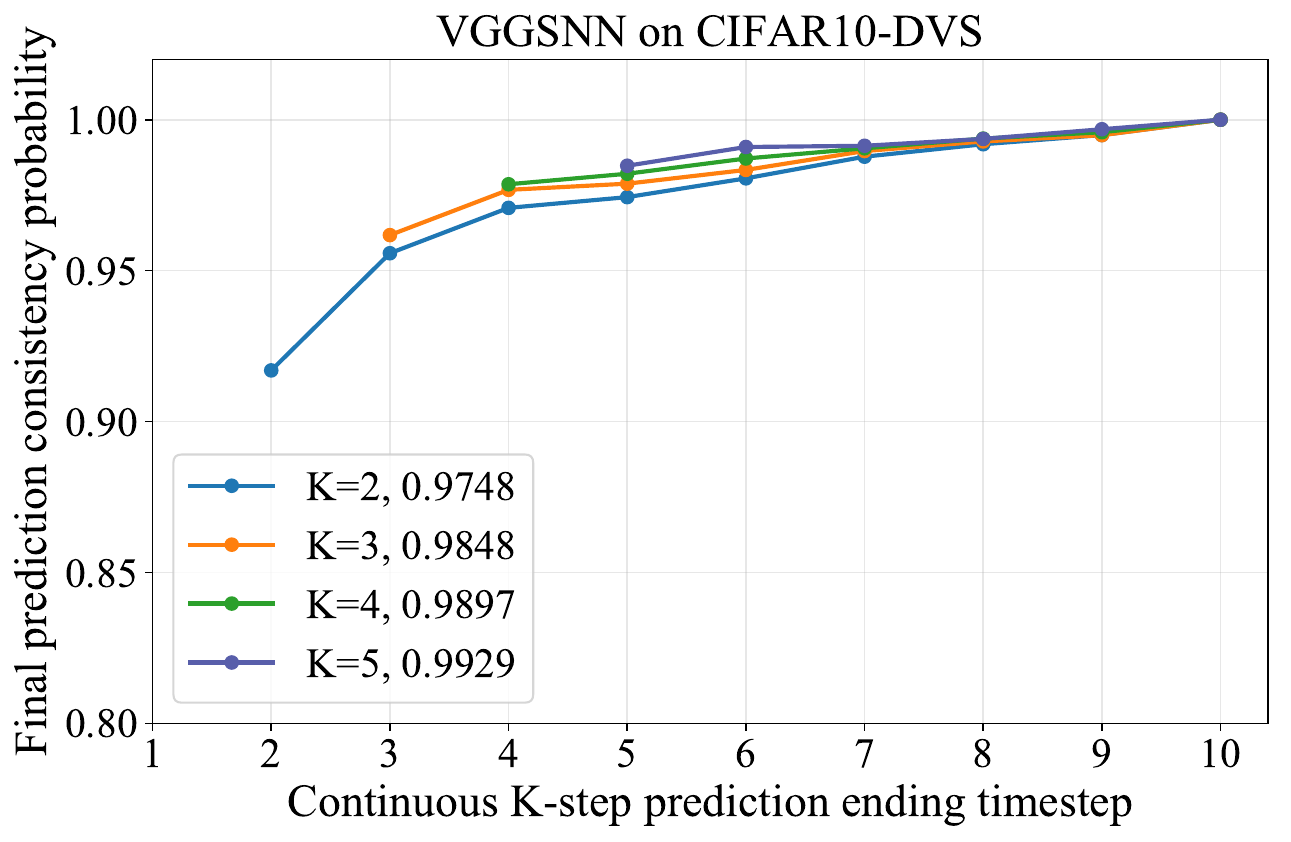}\hspace{-2mm}
	}
\subfloat[QKFormer on CIFAR10-DVS]
	{
	\includegraphics[width=0.25\textwidth]{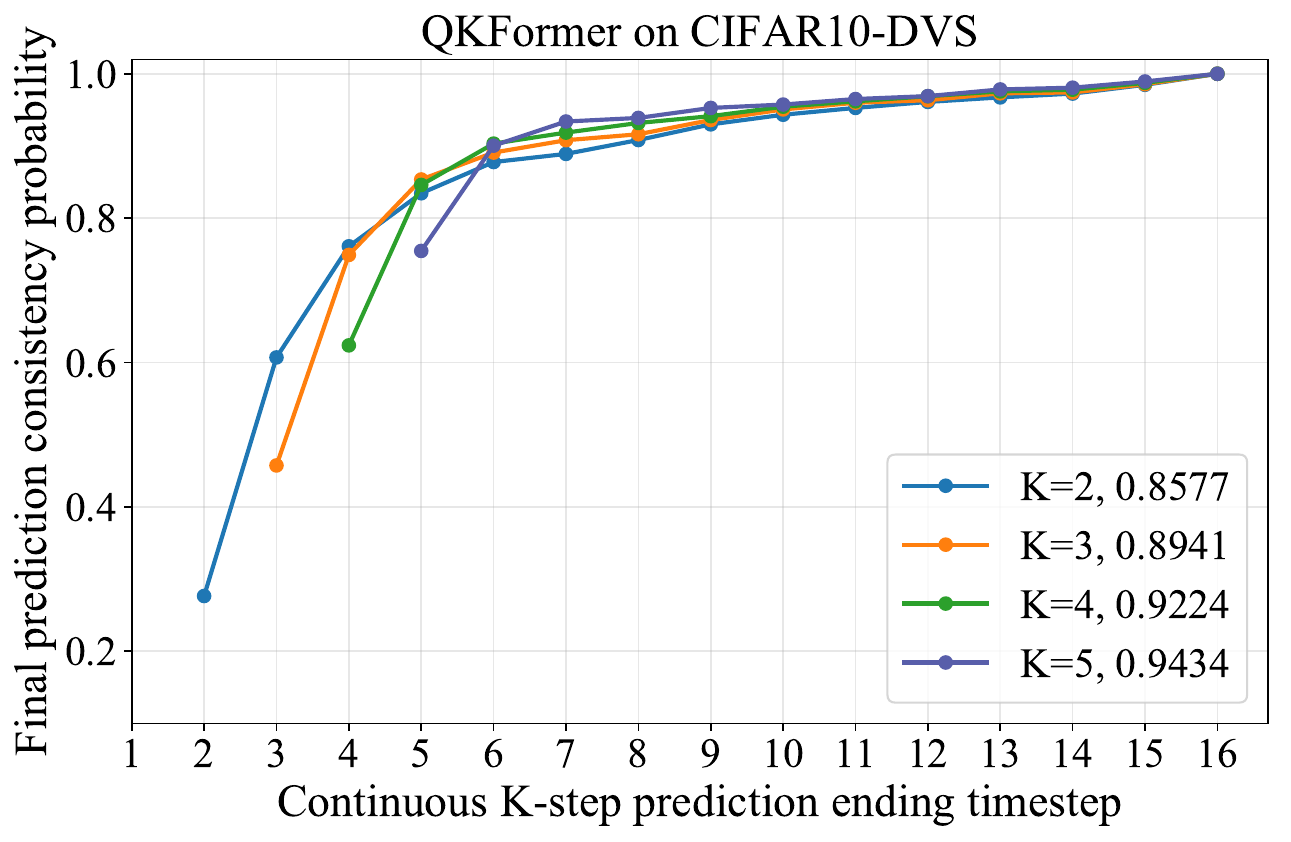}\hspace{-2mm}
	}
\subfloat[QKFormer on DVS-Gesture]
	{
	\includegraphics[width=0.25\textwidth]{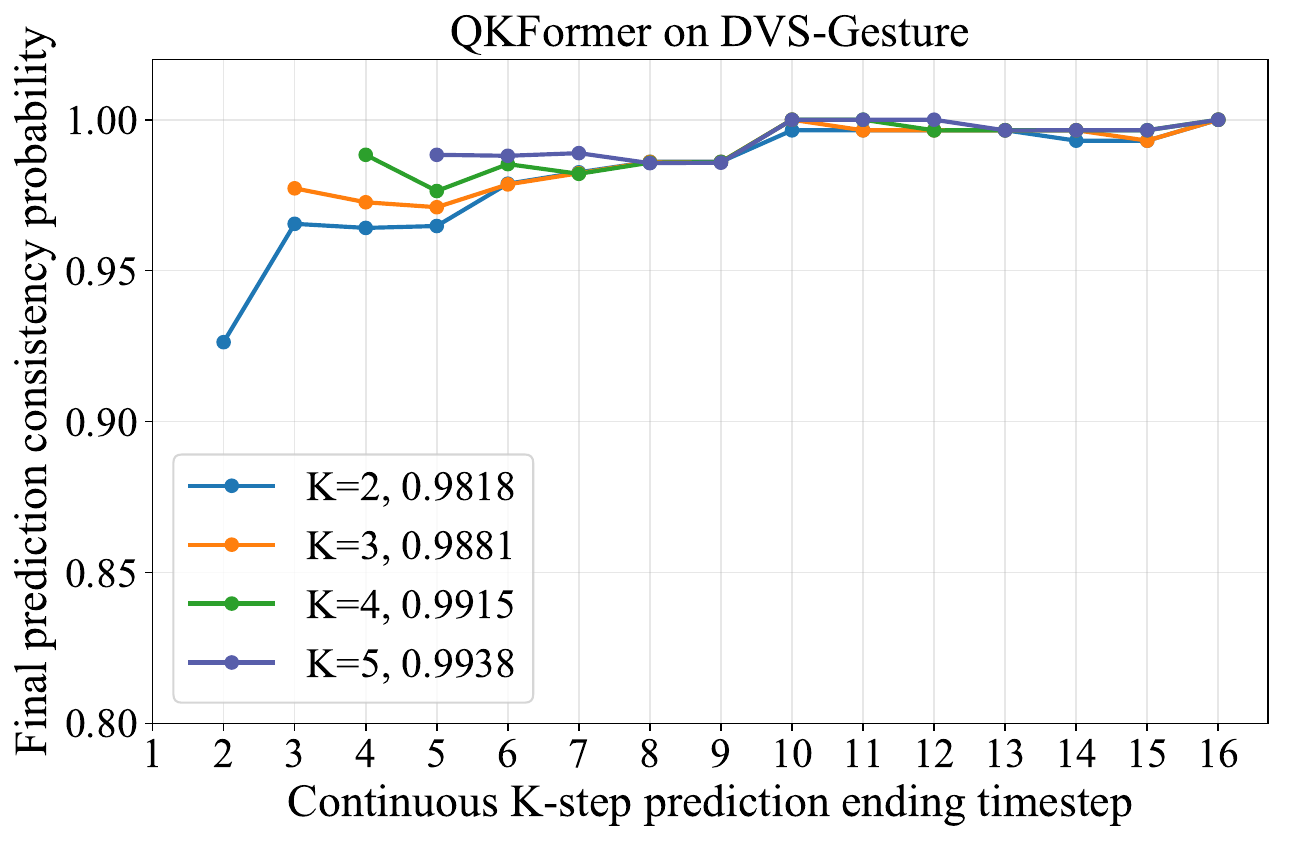}\hspace{-2mm}
	}
\subfloat[MaxFormer on ImageNet]
	{
	\includegraphics[width=0.25\textwidth]{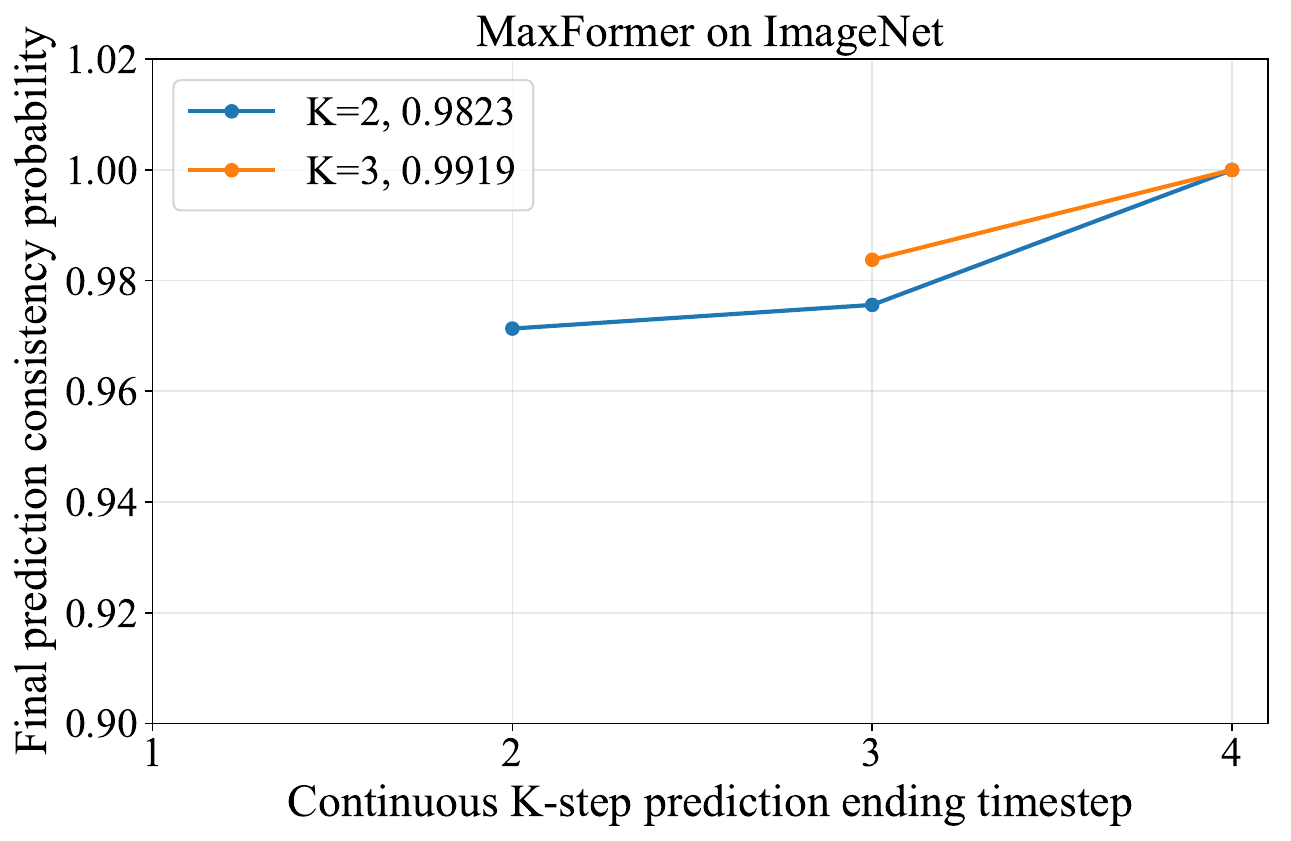}
	}
\vskip -0.12in
\caption{The consistency probability between the K consecutive predictions generated by the SNN and the final prediction. The observed trends indicate that the SNN's temporal prediction consistency can quantitatively approximate its prediction stability.}
\label{fig2_K_prob}
\vskip -0.2in
\end{figure*}

\begin{proposition}[Markovian Output Dynamics and Asymptotic Prediction Stability]
\label{prop:amc}
Under Assumption~\ref{ass:increments}, for a fixed input $x$, the cumulative output process 
$\{O_t(x)\}$ is Markovian, and its induced prediction $s_t$ satisfies $s_{t+1}\perp\{s_1,\ldots,s_{t-1}\}\mid O_t(x)$. Furthermore, for $c^\star=\arg\max_c\mu_c(x)$ with margin $\Delta=\mu_{c^\star}(x)-\max_{c\ne c^\star}\mu_c(x)>0$,
\begin{equation}
\label{eq:hoeffding}
    P(s_t\ne c^\star\mid x)
    \le (C-1)\exp(-\kappa t\Delta^2),
\end{equation}
where $\kappa=1/(8M^2)$. Consequently, the prediction sequence almost surely stabilizes at $c^\star$ after a finite number of timesteps.
\end{proposition}

The exponential rate in Eq.~\eqref{eq:hoeffding} is governed by the classification margin $\Delta$, suggesting that samples with larger margins can achieve stable predictions more rapidly. This provides a theoretical motivation for sample-specific inference timesteps.

\begin{proposition}[Consistency after stabilization]
\label{prop:irrev}
For any $t\ge K$, if the prediction has stabilized by timestep $t-K+1$, then the subsequent $K$ predictions are identical. In particular,
\begin{equation*}
P\left(\mathrm{Con}_K(t)\mid\mathrm{Abs}_{t-K+1}\right)=1,
\end{equation*}
whenever the conditioning event has positive probability.
\end{proposition}

\begin{assumption}[Bounded transient persistence]
\label{ass:pstay}
For the timesteps and consistency lengths under consideration, there exists a constant
$p_{\mathrm{stay}}\in(0,1)$ such that
\begin{equation*}
\begin{aligned}
P\left(s_{u+1}=s_u\mid
\mathrm{Con}_j(u),
\overline{\mathrm{Abs}}_u\right) \le p_{\mathrm{stay}},
\end{aligned}
\end{equation*}
whenever the conditioning event has positive probability, where $\mathrm{Con}_1(u)$ holds by definition.
\end{assumption}

Assumption~\ref{ass:pstay} characterizes the persistence of predictions before stabilization.
It allows the transition probability to depend on the observed consistency length and provides a uniform upper bound over the considered range. The parameter $p_{\mathrm{stay}}$ is introduced for theoretical analysis and is not required during CATE inference.

\begin{theorem}[Consistency and prediction stability]
\label{thm:kstep}
Under Proposition~\ref{prop:irrev} and Assumption~\ref{ass:pstay}, for $t\ge K$ and $r=t-K+1$, we have
\begin{equation}
\label{eq:posterior}
P\left(\mathrm{Abs}_t\mid\mathrm{Con}_K(t)\right)
\ge
\frac{\pi_r}
{\pi_r+(1-\pi_r)p_{\mathrm{stay}}^{K-1}},
\end{equation}
provided that $P(\mathrm{Con}_K(t))>0$.
\end{theorem}

Theorem~\ref{thm:kstep} shows that, for a fixed window starting point with a positive stabilization prior, the contribution of transient prediction runs decreases exponentially with the consistency length $K$. This motivates the use of temporal prediction consistency as a probabilistic indicator of prediction stability.

\begin{theorem}[Detection delay and premature exit]
\label{thm:approx}
Let $t^\star$ denote the prediction stabilization timestep and define the hard consistency-based exit timestep as
\[
\hat T_K^\star=
\min\left(
\{t\le T:\mathrm{Con}_K(t)\}\cup\{T\}
\right).
\]
Then
\begin{equation}
\label{eq:delay_bound}
\hat T_K^\star
\le \min\{T,t^\star+K-1\}.
\end{equation}
If $t^\star\le T$ and no $K$-step consistent prediction occurs before stabilization, then $0\le\hat T_K^\star-t^\star\le K-1$.
\end{theorem}

\begin{corollary}[Choice of consistency length]
\label{cor:control}
Under the conditions of Theorem~1, fix a window start $r$ with $0<\pi_r<1$ and a target error $\epsilon\in(0,1)$. Let $K\ge 1$ be an integer in the range covered by Assumption~2, and set $t=r+K-1$. If\[
K \ge 1+
\frac{\ln\!\bigl((1-\pi_r)/(\pi_r\epsilon)\bigr)}
     {\ln(1/p_{\mathrm{stay}})},
\]
then
\[
\Pr\!\left(\overline{\mathrm{Abs}}_t
      \mid \mathrm{Con}_K(t)\right)\le\epsilon .
\]
\end{corollary}

The above analysis shows that the temporal prediction consistency of an SNN can serve as a quantitative indicator of its state of convergence, and that error decreases as $K$ increases. Indeed, Fig.~\ref{fig2_K_prob} shows the final prediction consistency of the SNN after it has stabilized over $K$ consecutive timesteps. The results show that prediction consistency increases directly with $K$, even exceeding 99\%. This provides further experimental confirmation that the temporal prediction consistency of SNNs is a quantifiable measure of convergence.

Based on this, the proposed spatio-temporal joint metric evaluates the convergence state of an SNN by considering temporal prediction consistency. First, the SNN's consistent prediction timesteps are recorded by a temporal consistency counter $c$:
\begin{equation}
c_t = \!\!\left\{
\begin{array}{cl}
\!\! c_{t-1}+1, \!\!\!\! & s_t=s_{t-1} \\
\!\! 1, \!\!\!\! & s_t \ne s_{t-1} \vee t=1\\
\end{array}.
\!\!\right.
\label{eq5}
\end{equation}
Once the counter $c_t$ reaches the threshold $K$, it is approximately considered that the SNN's prediction has converged. Next, we employ prediction confidence $p_t =\text{max}(\text{softmax}(O_{t}))$ as an additional metric to represent spatial states, enabling samples with extremely high confidence to exit quickly. Therefore, the early exit timestep based on the spatio-temporal joint metric can be formulated as:
\begin{equation}
\label{eq9}
T^\star  = \min\left\{ t \in \{1, 2, \dots, T\} \mid c_t \ge K~\text{or}~p_t \ge \theta_0 \right\},
\end{equation}
where $K$ and $\theta_0$ represent the temporal prediction consistency threshold and the fast confidence exit threshold, respectively.

\begin{figure}[t]
\centering
\includegraphics[width=0.99\columnwidth]{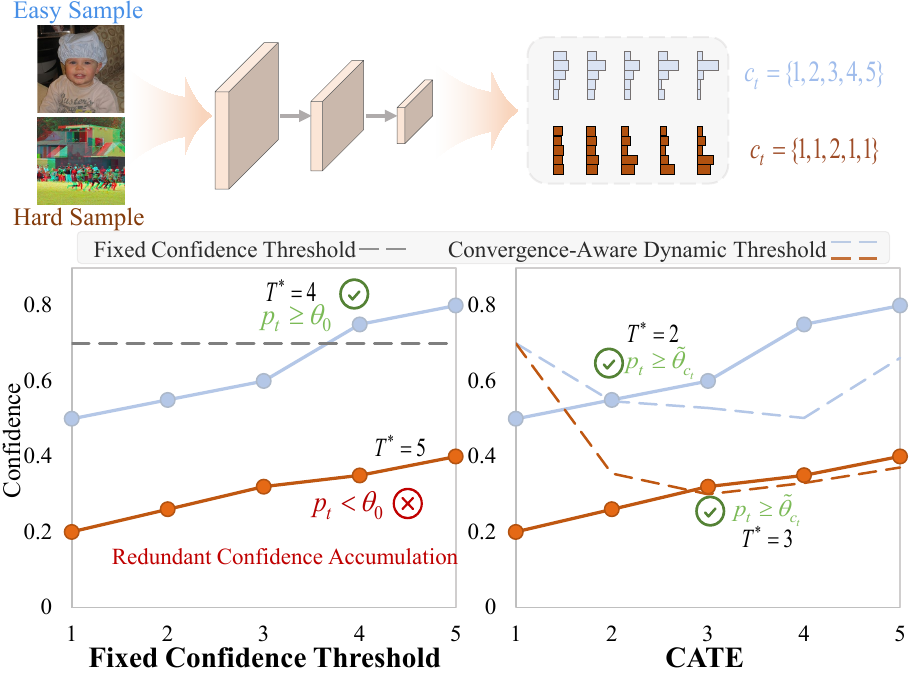}
\vskip -0.1in
\caption{CATE models the spatio-temporal states of the SNN and adaptively reduces the inference timestep with the convergence-aware dynamic threshold.}
\label{fig:CATE_overview}
\vskip -0.2in
\end{figure}

\subsection{Convergence-Aware Dynamic Threshold}

A rigid K-step limit could lead to two issues: (1) a large number of samples with a moderate difficulty that require at least $K$ timesteps to exit, and (2) an inability to guarantee the exit performance of samples with low confidence but consistent consecutive predictions. To enhance flexibility in early exit while ensuring performance, we relax this condition with a convergence-aware dynamic threshold, which establishes a lower bound of confidence during exit.

As shown in Theorem~\ref{thm:kstep} and Fig.~\ref{fig2_K_prob}, the error in the temporal consistency prediction decreases as the number of consistency prediction steps increases. In other words, the probability that it will reach a converged state increases. Therefore, as the temporal consistency counter $c$ increases, the lower bound of the desired confidence threshold should decrease. This ensures that stricter confidence constraints are imposed on unconverged predictions while allowing more converged predictions to exit more easily. Specifically, we first define the convergence-aware dynamic threshold $\tilde{\theta}_{c_t}$. Next, we relax the $K$-step consistency constraint so that exit is allowed at any timestep, as long as the convergence-aware dynamic threshold $\tilde{\theta}_{c_t}$ is met. Thus, Eq.~\ref{eq9} is relaxed to:
\begin{equation}
T^\star = \min\left\{ t \in \{1, 2, \dots, T\} \mid p_t \ge \tilde{\theta}_{c_t}\right\}.
\label{eq10}
\end{equation}
To ensure the convergence-aware properties of $\tilde{\theta}_{c_t}$, we evaluate the proportion of $c_t$ in relation to its original $K$-step threshold, then apply linear decay:
\begin{equation}
\label{eq11}
\tilde{\theta}_{c_t} = (1-(1-\rho) \text{min}(\frac{c_t-1}{K-1},1)) \theta_{t}.
\end{equation}
where $\rho$ is the decay coefficient, ensuring that the lower bound of the dynamic threshold $\tilde{\theta}_{c_t}$ satisfies $\tilde{\theta}_{K} = \rho \theta_t$. Note that $\theta_t$ is derived from $\theta_0$ by applying an exponential moving average adjustment based on the SNN's output confidence. This mitigates the instability caused by an excessively low or high initial reference threshold $\theta_0$:
\begin{equation}
\theta_t = (1-\beta) \theta_{t-1} + \beta p_t,
\label{eq:thetat}
\end{equation}
where $\beta$ is the smoothing coefficient.

In this way, CATE has evolved into a generalized, confidence-based early exit paradigm that captures the spatio-temporal state of the SNN simultaneously. In particular, the standard fixed confidence threshold-based early exit can be viewed as a special case of CATE where $\rho =1, \beta = 0$. Fig.~\ref{fig:CATE_overview} provides a visual comparison of CATE and the standard fixed confidence threshold-based early exit.

\vspace{-0.1in}
\section{Experiments}

To validate the effectiveness and generalizability of the CATE early exit framework, we conducted experiments on various foundational SNN architectures across 1D (SHD~\cite{SHD}), 2D (CIFAR10-DVS~\cite{CIFAR10-DVS}, DVS-Gesture~\cite{DVS-Gesture}, and ImageNet), and 3D (ModelNet40~\cite{Wu_2015_CVPR}) benchmarks. We trained these SNNs from scratch and employed CATE, except for utilizing the pre-trained MaxFormer model on ImageNet. Please refer to the \textbf{Supplementary Material} for detailed settings.

\vskip -0.2in
\subsection{Ablation Study}

\begin{figure}[t]
\centering
\subfloat
	{
	\includegraphics[width=0.5\columnwidth]{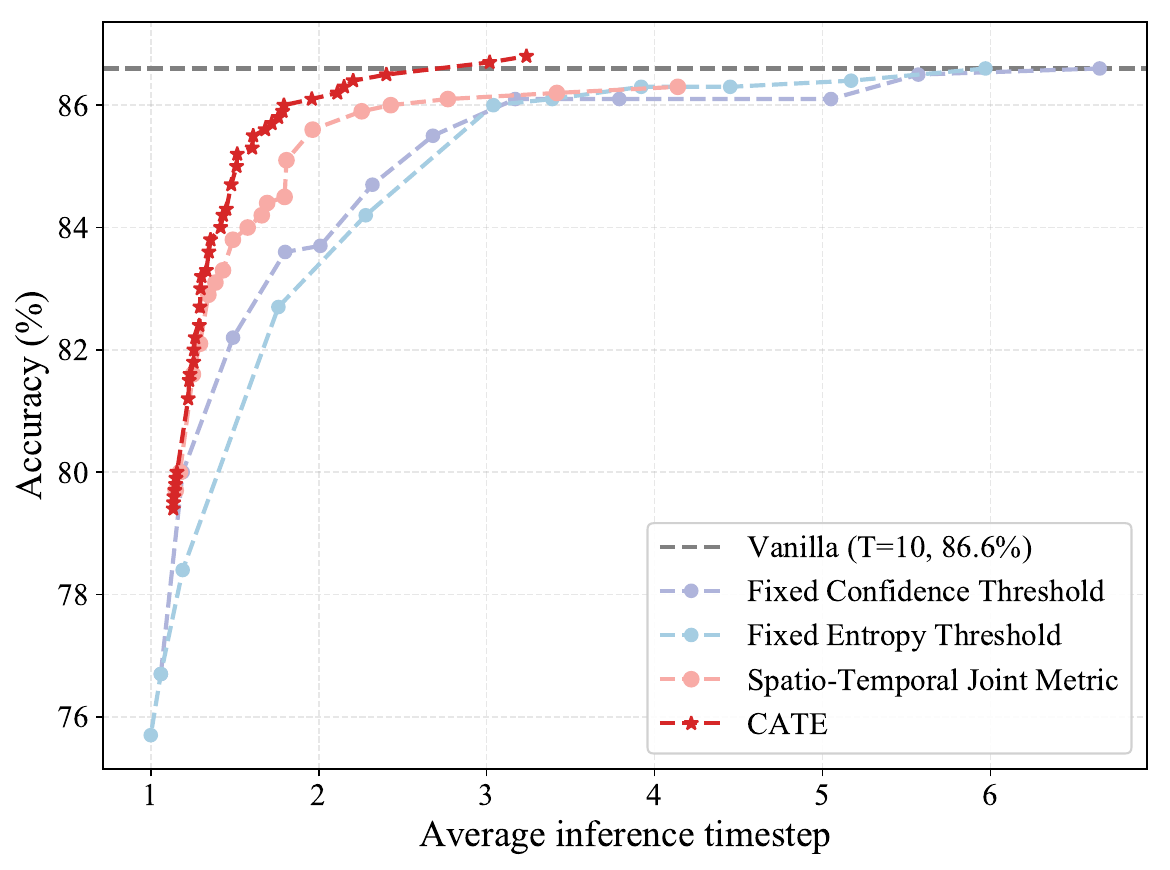}
	}
\hspace{-0.12in}
\subfloat
	{
	\includegraphics[width=0.5\columnwidth]{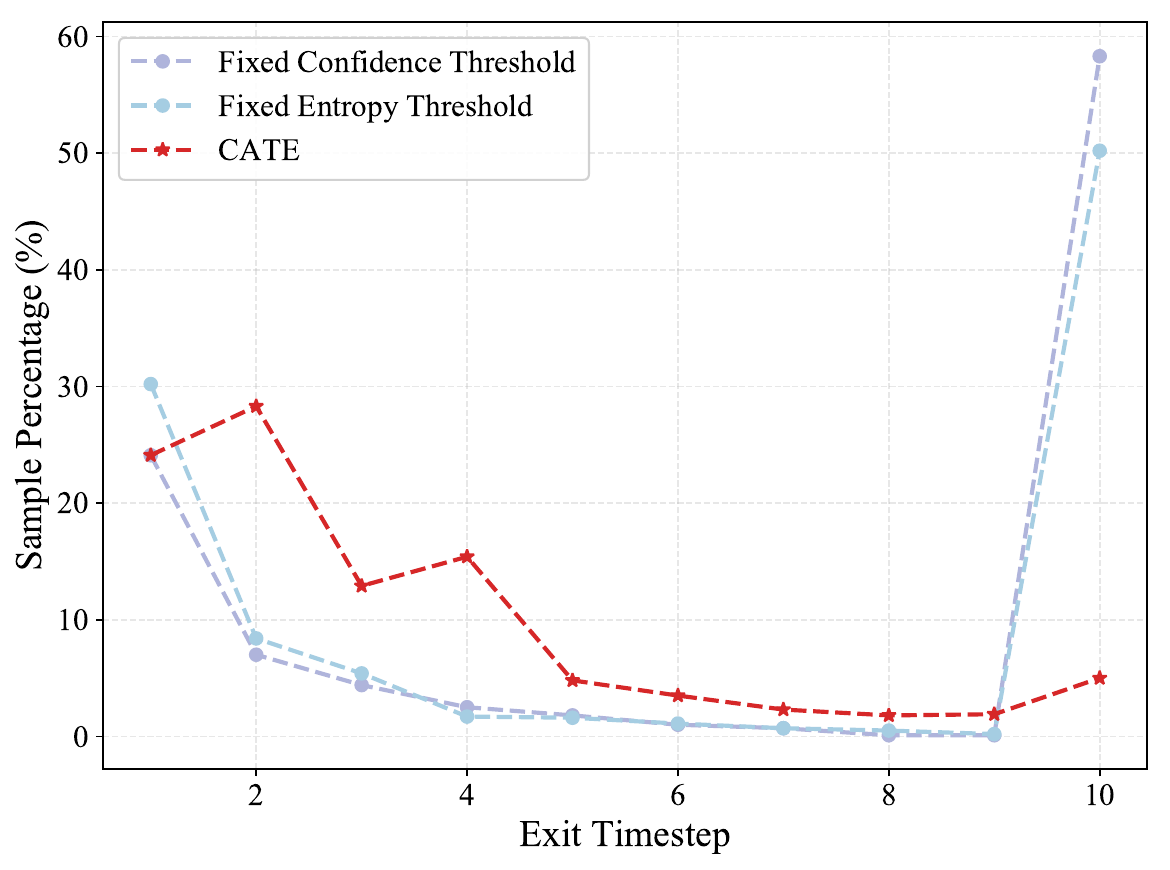}\hspace{-2mm}
	}
\vskip -0.12in
\caption{Comparison of the VGGSNN architecture on CIFAR10-DVS. Left: Ablation study of the Pareto-optimal curve for efficiency and performance. Right: Comparison of early exit timestep distributions.}
\label{fig_ablation}
\vskip -0.1in
\end{figure}

\textbf{Effectiveness.} To validate the effectiveness of CATE, we performed ablation studies on CIFAR10-DVS with VGGSNN. Fig.~\ref{fig_ablation} (left) shows the Pareto-optimal curves for CATE and the fixed-confidence/entropy threshold method, illustrating the trade-off between efficiency and performance. The results demonstrate that CATE yields significantly better trade-offs than other methods. In particular, CATE achieves both efficiency and performance gains by mitigating prediction drift.

Table~\ref{tab:com_t} compares the timesteps of different methods for both correctly and incorrectly predicted samples. The results show that the fixed confidence and entropy threshold methods have an exit timestep close to the full $T=10$ for incorrectly predicted samples, while CATE reduces this timestep by approximately 40\%. Furthermore, Fig.~\ref{fig_ablation} (right) compares the distribution of exit timesteps across the three methods, showing that fixed-threshold methods cause over half of the samples to run for the full timestep, whereas CATE significantly alleviates this issue. This confirms that existing methods suffer from redundant confidence accumulation in incorrectly predicted samples and validates the effectiveness of convergence-aware early exit.

\begin{table}[!t]
 \centering
\tabcolsep=0.02\columnwidth
 \begin{threeparttable}
 \scalebox{0.8}{
 \begin{tabular}{lcccc}
  \toprule
   Method  & $T_{total} \downarrow$ & $T_{cor} \downarrow$ & $T_{inc} \downarrow$ & Acc. (\%) $\uparrow$\\
  \midrule
  Fixed-Conf~\cite{SEENN} & 6.65 & 6.15 & 9.93 & 86.6\\
  Fixed-Ent~\cite{10247869} & 5.97 & 5.38 & 9.84 & 86.6\\
  \hline
  & \textbf{3.00} & \textbf{2.52} & \textbf{6.09} & \textbf{86.6}\\
  \multirow{-2}{*}{\textbf{CATE}} & \textbf{3.24} & \textbf{2.79} & \textbf{6.14} & \textbf{86.8}\\
  \bottomrule
 \end{tabular}
 }
 \end{threeparttable}
 \vskip -0.1in
 \caption{Comparison of inference timesteps for correctly predicted $T_{cor}$ and incorrectly predicted $T_{inc}$ samples between CATE and the fixed confidence (Fixed-Conf)/entropy (Fixed-Ent) threshold methods.}
\label{tab:com_t}
\vskip -0.22in
\end{table}

\textbf{Energy consumption analysis.} Table~\ref{tab:com_power} compares the average inference energy of CATE and other methods. The results show that CATE reduced average inference latency and energy consumption by 67.6\% and 66.07\%, respectively, while also improving accuracy by 0.2\%. Compared to the fixed confidence threshold method, CATE reduces the number of timesteps and energy consumption by 50\%.

\begin{figure}[!t]
\centering
\includegraphics[width=0.99\columnwidth]{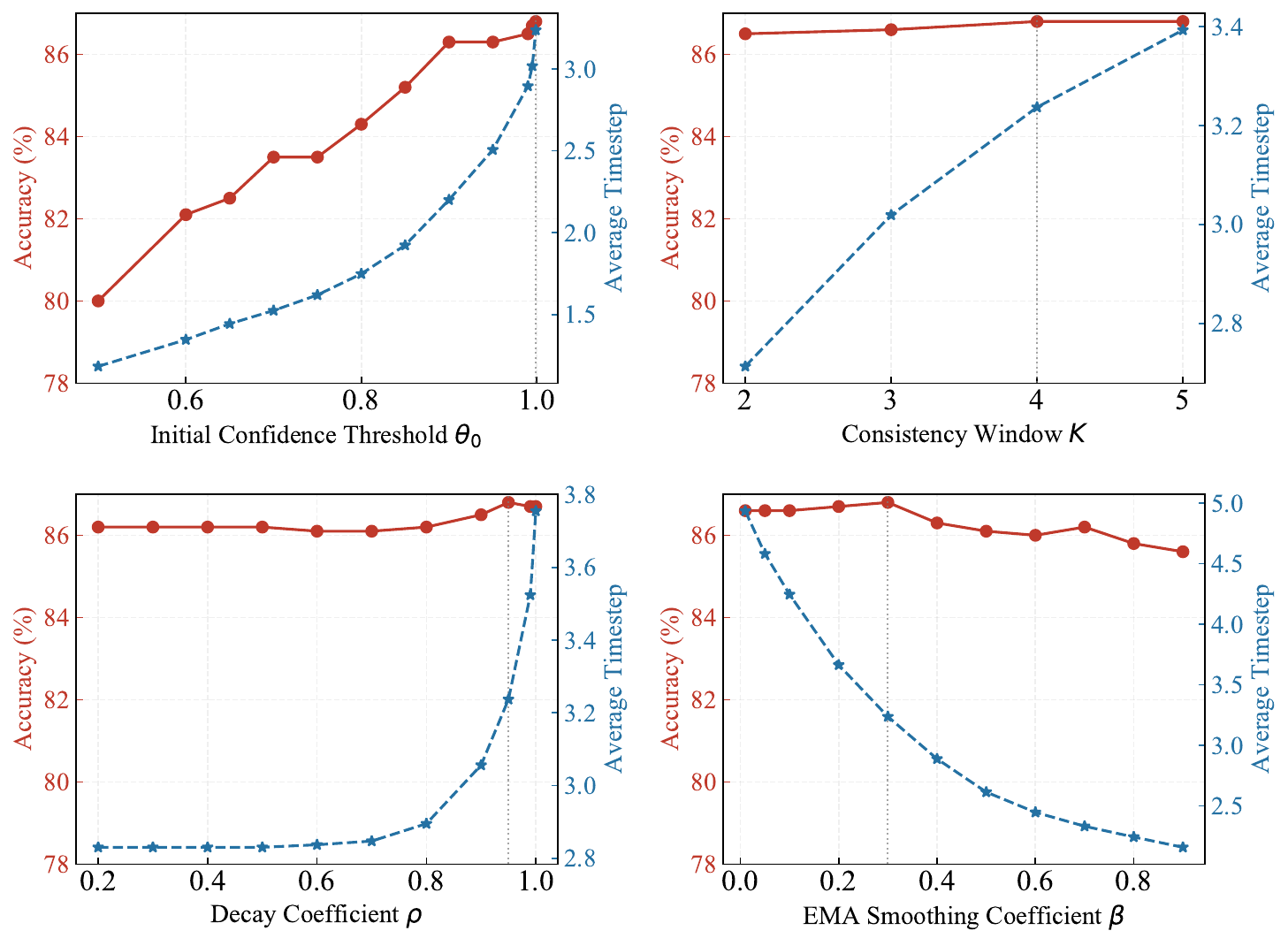}
\vskip -0.13in
\caption{The influence of hyperparameters on CATE. CATE's performance is sensitive only to the initial confidence threshold $\theta_0$ and is robust to other parameters.}
\label{fig_sensitivity}
\vskip -0.15in
\end{figure}

\begin{table}[!t]
 \centering
\tabcolsep=0.015\columnwidth
 \begin{threeparttable}
 \scalebox{0.76}{
 \begin{tabular}{lccc}
  \toprule
  Method  & $T_{avg} \downarrow$ & Energy ($\times 10^6 pJ$) $ \downarrow$  & Acc. (\%) $\uparrow$ \\
  \midrule
  Vanilla & 10 & 882.59 & 86.6 \\
  Fixed-Conf~\cite{SEENN} & 6.65$_{\downarrow 33.5\%}$ & 586.50$_{\downarrow 33.55\%}$ & 86.6 \\
  Fixed-Ent~\cite{10247869} & 5.97$_{\downarrow 40.3\%}$ & 527.80$_{\downarrow 40.20\%}$ & 86.6 \\
  \hline
  \textbf{CATE} & \textbf{3.24}$_{\downarrow 67.6\%}$ & \textbf{299.50}$_{\downarrow 66.07\%}$ & \textbf{86.8}$_{\uparrow 0.2\%}$ \\
  \bottomrule
 \end{tabular}
 }
 \end{threeparttable}
 \vskip -0.1in
 \caption{Sample-level inference energy consumption comparison with the VGGSNN architecture on CIFAR10-DVS.}
\label{tab:com_power}
\vskip -0.15in
\end{table}

\begin{table}[!t]
\centering
 \tabcolsep=0.001\columnwidth
 \begin{threeparttable}
 \scalebox{0.66}{
 \begin{tabular}{p{0.1in}llcc}
  \toprule
   & Method & Architecture & $T \downarrow$ & Acc. (\%) $\uparrow$ \\
  \midrule
  \multirow{15}{*}{\rotatebox{90}{\textbf{CIFAR10-DVS}}}
  & $A^2SG^{ICML'26}$~\cite{kang2026asg} & VGGSNN & 4 & 82.4\\
  & MPS$^{ICLR'25}$~\cite{MPS} & VGGSNN & 4 & 83.2\\
  & Stable Spike$^{CVPR'26}$~\cite{StableSpike} & VGGSNN & 4 & 83.7\\
  & PIT$^{ICLR'26}$~\cite{yan2026advancing} & VGG11 & 10 & 81.5\\
   & DS-ATGO$^{AAAI'26}$~\cite{jiang2026ds} & VGGSNN & 10 & 83.7\\
    & MELIF$^{ICLR'26}$~\cite{MELIF} & VGGSNN & 10 & 86.1\\
      & SEENN-I$^{NeurIPS'23}$~\cite{SEENN} & VGGSNN & 6.65 & 86.6\\
      & SEENN-II$^{NeurIPS'23}$~\cite{SEENN} & VGGSNN & 5.77 & 86.6\\
        & DT-SNN$^{DAC'23}$~\cite{10247869} & VGGSNN & 5.17 & 86.4\\
  \cline{2-5}
  & \textbf{CATE} & VGGSNN & 3.24 & \textbf{86.8}\\
  \cline{2-5}
  & Max-Former$^{NeurIPS'25}$~\cite{MaxFormer} & MaxFormer & 16 & 84.2\\ 
   & QKFormer$^{NeurIPS'24}$~\cite{QKFormer} & QKFormer & 16 & 84.0\\ 
      & SNN-ViT$^{ICLR'25}$~\cite{wang2025spiking} & SNN-ViT & 16 & 82.3\\
   & Spikingformer$^{AAAI'26}$~\cite{zhou2026spikingformer} & Spikingformer & 16 & 81.4\\
   & DT-SNN$^{DAC'23}$~\cite{10247869} & QKFormer & 11.69 & 83.9\\
   \cline{2-5}
  & \textbf{CATE} & QKFormer & 11.23 & \textbf{84.2}\\ 
  \hline
  \multirow{10}{*}{\rotatebox{90}{\textbf{DVS-Gesture}}}
    & QKFormer$^{NeurIPS'24}$~\cite{QKFormer} & QKFormer & 16 & 98.60\\
     & SpikingResformer$^{CVPR'24}$~\cite{Shi_2024_CVPR} & SpikingResformer & 16 & 98.60\\
      & Spikingformer$^{AAAI'26}$~\cite{zhou2026spikingformer} & Spikingformer & 16 & 98.60\\
      & Max-Former$^{NeurIPS'25}$~\cite{MaxFormer} & MaxFormer & 16 & 98.60\\ 
   & MPS$^{ICLR'25}$~\cite{MPS} & SpikingResformer & 5 & 94.44\\
   & Stable Spike$^{CVPR'26}$~\cite{StableSpike} & QKFormer & 4 & 95.49\\
   & SEENN-I$^{NeurIPS'23}$~\cite{SEENN} & QKFormer & 5.83 & 98.26\\
    & DT-SNN$^{DAC'23}$~\cite{10247869} & QKFormer & 4.31 & 97.22\\
  \cline{2-5}
  & & & 3.64 & \textbf{97.57}\\
   & \multirow{-2}{*}{\textbf{CATE}} & \multirow{-2}{*}{QKFormer} & 5.65 & \textbf{98.61}\\
  \bottomrule
 \end{tabular}
 }
 \end{threeparttable}
 \vskip -0.1in
  \caption{Comparative results (\%) on neuromorphic datasets.}
 \label{tab:com_neuro}
\vskip -0.25in
\end{table}

\textbf{Hyperparameter sensitivity.} Fig.~\ref{fig_sensitivity} shows CATE’s sensitivity to its four hyperparameters on CIFAR10-DVS. Initial confidence threshold $\theta_0$ has the greatest influence and can serve as a monotonic control parameter that adjusts the balance between accuracy and efficiency according to inference requirements. In contrast, the remaining three hyperparameters have a minimal impact on performance, affecting only the inference timestep. In particular, the convergence-aware dynamic threshold significantly reduces CATE’s dependence on the hard constraint $K$. This makes CATE easy to tune according to the actual needs of the inference scenario. Please refer to the \textbf{Supplementary Material} for more detailed hyperparameter settings and quantitative results.

\vspace{-0.1in}
\subsection{Comparison with Other Methods} 

\textbf{2D neuromorphic and static benchmarks.} Table~\ref{tab:com_neuro} shows the comparative results on neuromorphic datasets. On CIFAR10-DVS, CATE achieved an accuracy of 86.8\% with an average timestep of 3.24, and reduced the timestep of QKFormer by 30\% while yielding performance gains. On DVS-Gesture, CATE also reduced the timestep by 65\% without compromising performance. Furthermore, Table~\ref{tab:com_imagenet} shows results on the large-scale ImageNet benchmark, where Max-Former’s inference timestep was reduced by 32.5\% without sacrificing performance, demonstrating CATE’s scalability.

\textbf{1D speech and 3D point cloud benchmarks.} Tables~\ref{tab:com_shd} and~\ref{tab:com_modelnet} show the comparative results for the 1D SHD speech dataset and the 3D ModelNet40 point cloud dataset, respectively. Using the SpikCommander architecture, CATE reduced its timestep on SHD by 11.3\%, yet still maintained 95.51\% of its competitive performance. As for ModelNet40, CATE reduced the SDT timestep by 35\% and achieved performance gains in both OA and mAcc. This delivers competitive efficiency and performance advantages.

\begin{table}[!t]
 \centering
\tabcolsep=0.005\columnwidth
 \begin{threeparttable}
 \scalebox{0.7}{
 \begin{tabular}{llcc}
  \toprule
  Method  & Architecture & $T \downarrow$ & Acc.(\%)  $\uparrow$\\
  \midrule
  SDT~V2~\cite{yao2024spikedriven}$^{ICLR'24}$ & Meta-SpikeFormer-384 & $4$ & 74.10\\
  QKFormer~\cite{QKFormer}$^{NeurIPS'24}$ & HST-10-384 & $4$ & 78.80\\
  M-ViT+$\alpha$-SSA~\cite{Xiao_2025_CVPR}$^{CVPR'25}$ & $\alpha$-SSA-Swin-10-384 & $4$ & 77.89\\
  SNN-ViT~\cite{wang2025spiking}$^{ICLR'25}$ & SNN-ViT-8-256 & $4$ & 74.66\\
  Spikingformer~\cite{zhou2026spikingformer}$^{AAAI'26}$ & Spikingformer-8-384 & $4$ & 74.35\\
  \hline
  Max-Former~\cite{MaxFormer}$^{NeurIPS'25}$ & Max-10-384 & $4$ & 77.82\\
  SEENN-I$^{NeurIPS'23}$~\cite{SEENN} & Max-10-384 & 3.4 & 77.82\\
  DT-SNN$^{DAC'23}$~\cite{10247869} & Max-10-384 & 3.3 & 77.79\\
  \hline
  & &  2.9 & \textbf{77.82}\\
   \multirow{-2}{*}{\textbf{CATE}} & \multirow{-2}{*}{Max-10-384} & 3.4 & \textbf{78.02}\\
   \hline
  Max-Former~\cite{MaxFormer}$^{NeurIPS'25}$ & Max-10-768 & $4$ & 82.39\\
  SEENN-I$^{NeurIPS'23}$~\cite{SEENN} & Max-10-768 &3.3 & 82.44\\
  DT-SNN$^{DAC'23}$~\cite{10247869} & Max-10-768 & 3.4 & 82.35\\
  \hline
  & &  2.7 & \textbf{82.39}\\
   \multirow{-2}{*}{\textbf{CATE}} & \multirow{-2}{*}{Max-10-768} & 3.3 & \textbf{82.48}\\
  \bottomrule
 \end{tabular}
 }
 \end{threeparttable}
  \vskip -0.1in
 \caption{Comparative results on ImageNet.}
\label{tab:com_imagenet}
\vskip -0.15in
\end{table}

\begin{table}[!t]
 \centering
\tabcolsep=0.001\columnwidth
 \begin{threeparttable}
 \scalebox{0.8}{
 \begin{tabular}{lccc}
  \toprule
  Method  & Param (M) & $T \downarrow$ & Acc $\uparrow$\\
  \midrule
  DH-SFNN$^{NC'24}$~\cite{zheng2024temporal} & 0.05& 1000 & 92.10\\
  DCLS-Delays$^{ICLR'24}$~\cite{hammouamri2024learning} & 0.20& 100 & 95.07\\
  PMSN$^{IEEE~TNNLS'26}$~\cite{11604167} & 0.20& 250 & 95.10\\
  BrainTrace$^{NC'26}$~\cite{wang2026model} & - & 100 & 95.33\\
  SpikCommander$^{AAAI'26}$~\cite{Spikcommander} & 0.19 & 100 & 95.51\\
  DT-SNN$^{DAC'23}$~\cite{10247869} & 0.19 & 90.3 & 95.16\\
  SEENN-I$^{NeurIPS'23}$~\cite{SEENN} & 0.18 & 93.7 & 95.51\\
  \hline
  & &  88.7 & \textbf{95.51}\\
   \multirow{-2}{*}{\textbf{CATE}} & \multirow{-2}{*}{0.19} & 93.1 & \textbf{95.55}\\
  \bottomrule
 \end{tabular}
 }
 \end{threeparttable}
 \vskip -0.1in
  \caption{Comparative results (\%) on the 1D SHD dataset.}
\label{tab:com_shd}
 \vskip -0.18in
\end{table}

\begin{figure*}[t!]
\centering
\subfloat{%
  \raisebox{-.4\height}{\includegraphics[width=0.15\textwidth]{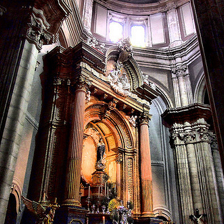}}%
  \hspace{-1mm}%
  \raisebox{-.4\height}{\includegraphics[width=0.34\textwidth]{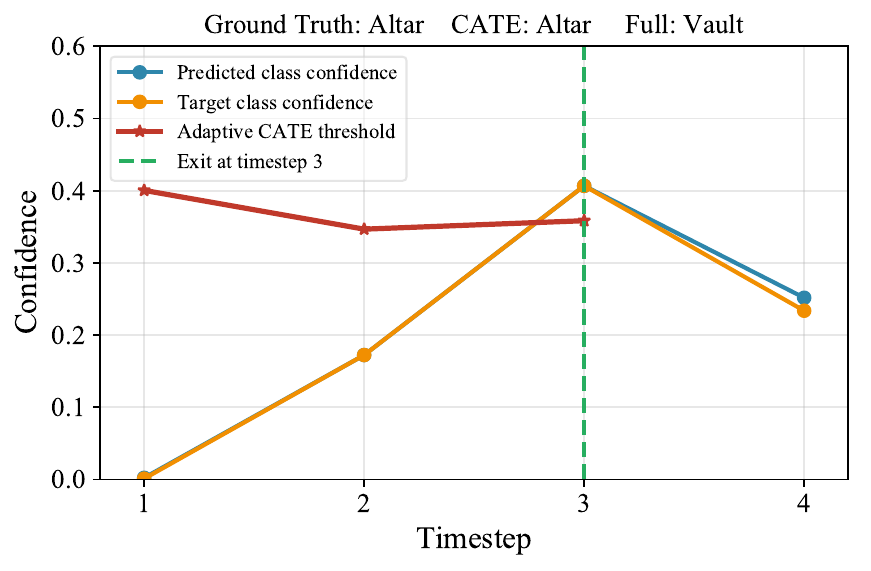}}%
}
\hfill
\subfloat{%
  \raisebox{-.4\height}{\includegraphics[width=0.15\textwidth]{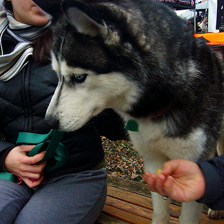}}%
  \hspace{-1mm}%
  \raisebox{-.4\height}{\includegraphics[width=0.34\textwidth]{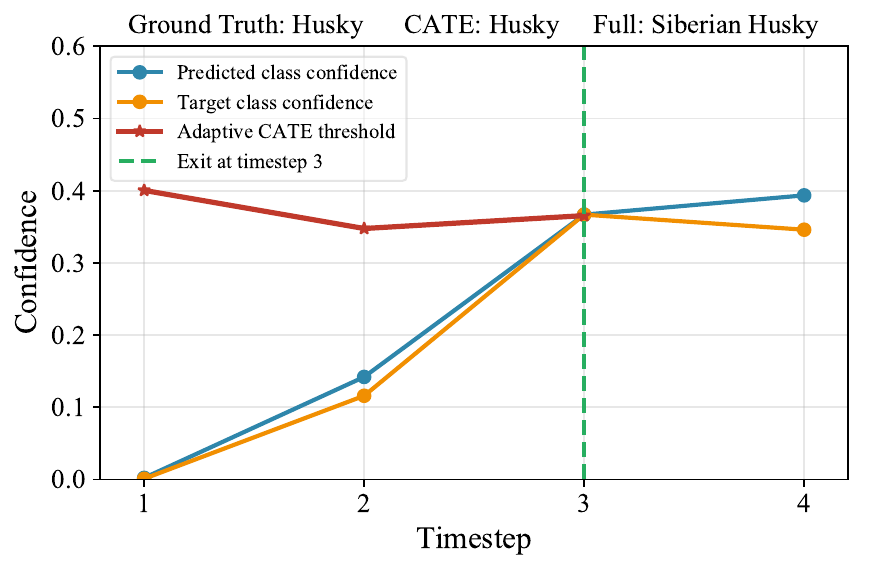}}%
}
\vskip -0.2in
\subfloat{%
  \raisebox{-.4\height}{\includegraphics[width=0.15\textwidth]{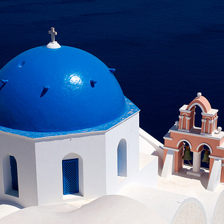}}%
  \hspace{-1mm}%
  \raisebox{-.4\height}{\includegraphics[width=0.34\textwidth]{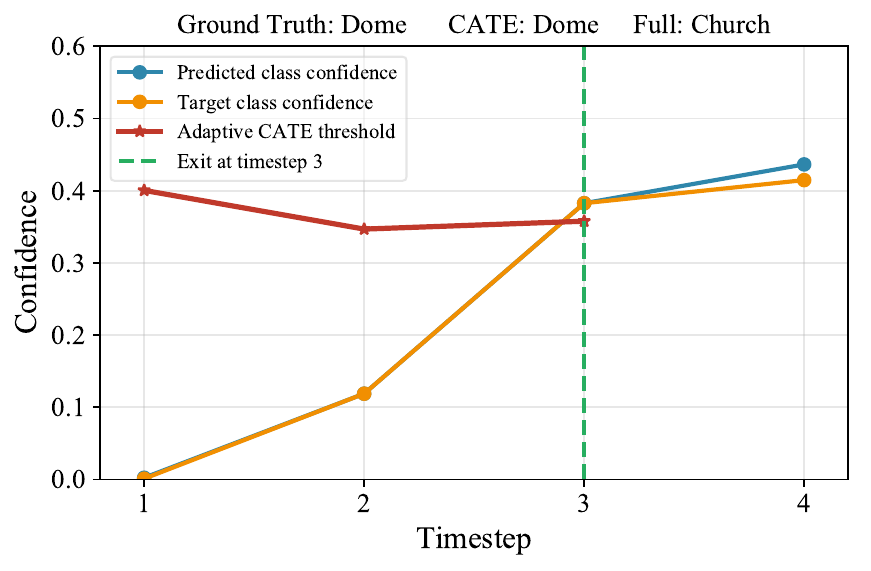}}%
}
\hfill
\subfloat{%
  \raisebox{-.4\height}{\includegraphics[width=0.15\textwidth]{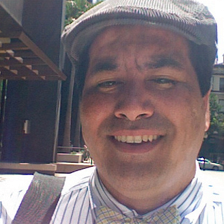}}%
  \hspace{-1mm}%
  \raisebox{-.4\height}{\includegraphics[width=0.34\textwidth]{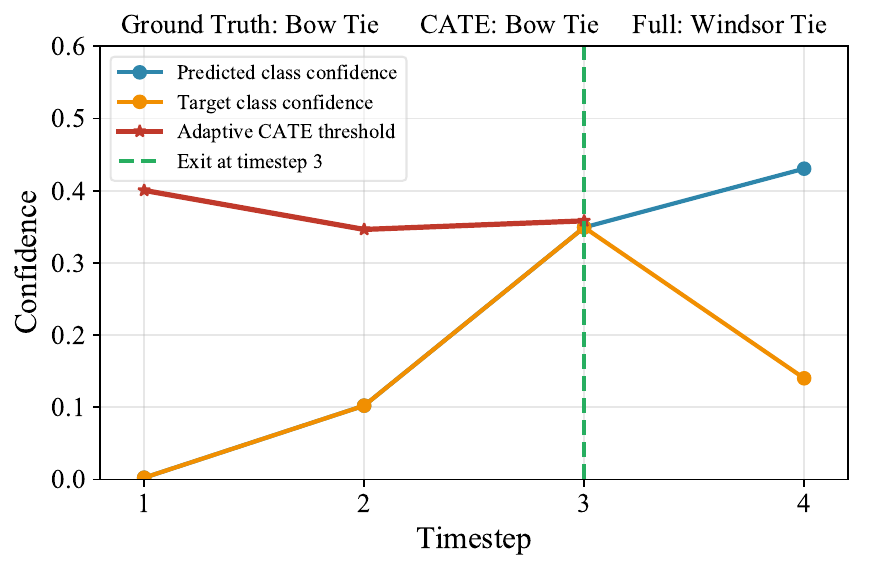}}%
}
\vskip -0.15in
\caption{SNNs are susceptible to prediction drift, whereby correct initial predictions are overturned by later incorrect predictions. CATE stops computations upon convergence, mitigating prediction drift while improving efficiency and performance.}
\label{fig:gain_samples}
\vskip -0.25in
\end{figure*}

\begin{figure}[t]
\centering
\subfloat[CATE $T^\star=1$]
	{
	\includegraphics[width=0.058\textwidth]{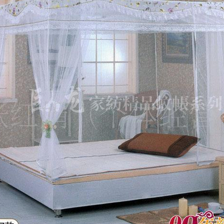}\hspace{-0.7mm}
    \includegraphics[width=0.058\textwidth]{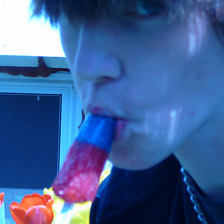}\hspace{-0.7mm}
    \includegraphics[width=0.058\textwidth]{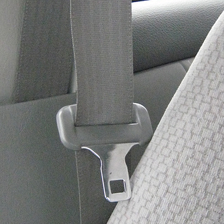}\hspace{-0.7mm}
    \includegraphics[width=0.058\textwidth]{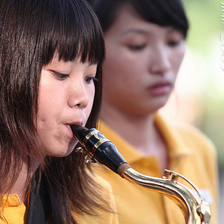}\hspace{-0.7mm}
    \includegraphics[width=0.058\textwidth]{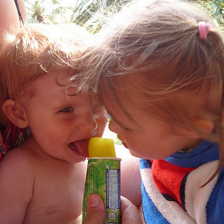}\hspace{-0.7mm}
    \includegraphics[width=0.058\textwidth]{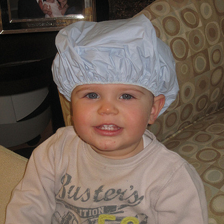}\hspace{-0.7mm}
    \includegraphics[width=0.058\textwidth]{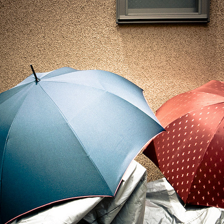}\hspace{-0.7mm}
    \includegraphics[width=0.058\textwidth]{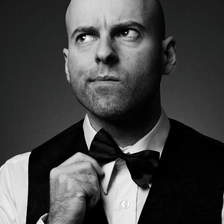}\hspace{-0.7mm}
	}
\vskip -0.01in
\subfloat[CATE $T^\star=2$]
	{
	\includegraphics[width=0.058\textwidth]{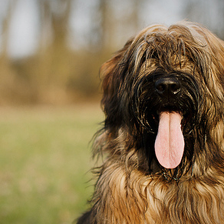}\hspace{-0.7mm}
    \includegraphics[width=0.058\textwidth]{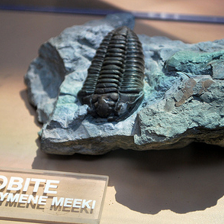}\hspace{-0.7mm}
    \includegraphics[width=0.058\textwidth]{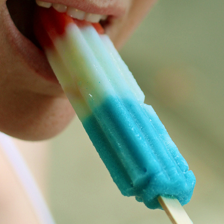}\hspace{-0.7mm}
    \includegraphics[width=0.058\textwidth]{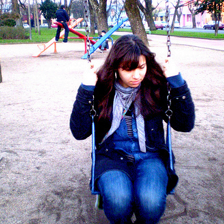}\hspace{-0.7mm}
    \includegraphics[width=0.058\textwidth]{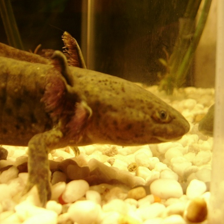}\hspace{-0.7mm}
    \includegraphics[width=0.058\textwidth]{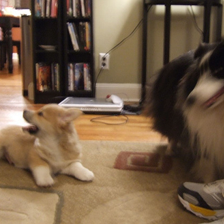}\hspace{-0.7mm}
    \includegraphics[width=0.058\textwidth]{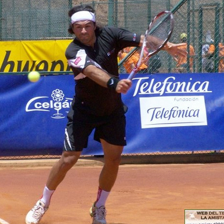}\hspace{-0.7mm}
    \includegraphics[width=0.058\textwidth]{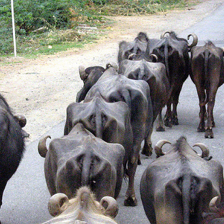}\hspace{-0.7mm}
	}
\vskip -0.01in
\subfloat[CATE $T^\star=3$]
	{
	\includegraphics[width=0.058\textwidth]{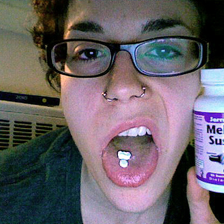}\hspace{-0.7mm}
    \includegraphics[width=0.058\textwidth]{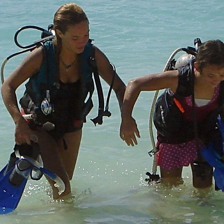}\hspace{-0.7mm}
    \includegraphics[width=0.058\textwidth]{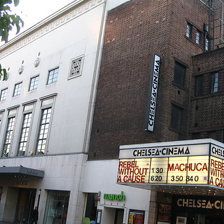}\hspace{-0.7mm}
    \includegraphics[width=0.058\textwidth]{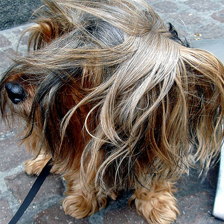}\hspace{-0.7mm}
    \includegraphics[width=0.058\textwidth]{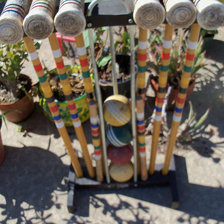}\hspace{-0.7mm}
    \includegraphics[width=0.058\textwidth]{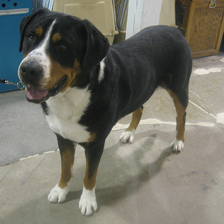}\hspace{-0.7mm}
    \includegraphics[width=0.058\textwidth]{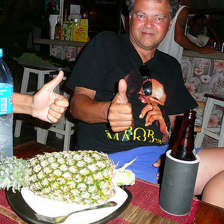}\hspace{-0.7mm}
    \includegraphics[width=0.058\textwidth]{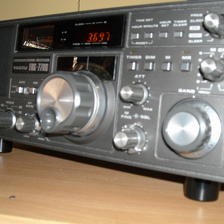}\hspace{-0.7mm}
	}
\vskip -0.01in
\subfloat[CATE $T^\star=4$]
	{
	\includegraphics[width=0.058\textwidth]{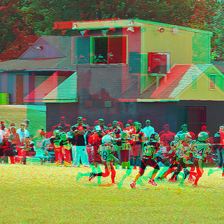}\hspace{-0.7mm}
    \includegraphics[width=0.058\textwidth]{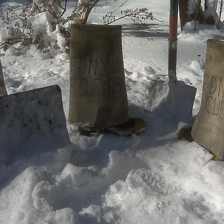}\hspace{-0.7mm}
    \includegraphics[width=0.058\textwidth]{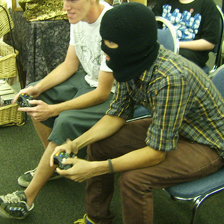}\hspace{-0.7mm}
    \includegraphics[width=0.058\textwidth]{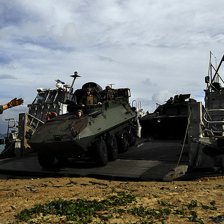}\hspace{-0.7mm}
    \includegraphics[width=0.058\textwidth]{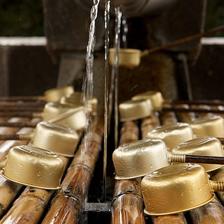}\hspace{-0.7mm}
    \includegraphics[width=0.058\textwidth]{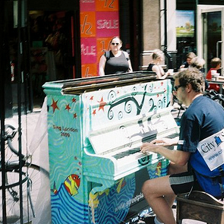}\hspace{-0.7mm}
    \includegraphics[width=0.058\textwidth]{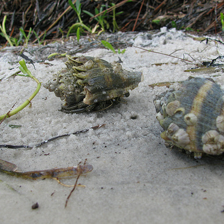}\hspace{-0.7mm}
    \includegraphics[width=0.058\textwidth]{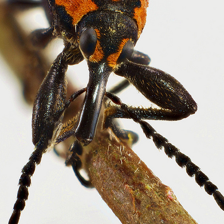}\hspace{-0.7mm}
	}
\vskip -0.15in
\caption{Visualization of samples with different inference timesteps in ImageNet by CATE.}
\label{fig_vis_sample}
\vskip -0.2in
\end{figure}

\begin{table}[!t]
 \centering
\tabcolsep=0.001\columnwidth
 \begin{threeparttable}
 \scalebox{0.76}{
 \begin{tabular}{lcccc}
  \toprule
  Method  & Param (M) & $T \downarrow$ & OA $\uparrow$ & mAcc $\uparrow$\\
  \midrule
  Spiking PointNet$^{NeurIPS'23}$~\cite{ren2023spiking} & 3.50 & 4 & 88.61 & 84.20\\
  P2SResLNet$^{AAAI'24}$~\cite{wu2024point} & 15.2 & 4 & 90.60 & 89.20\\
  SPT$^{AAAI'25}$~\cite{wu2025spiking} & 9.64 & 4 & 91.43 & 89.39\\
  E-3DSNN$^{AAAI'25}$~\cite{qiu2025efficient} & 3.27 & 4 & 91.70 & 88.40\\
  SDT$^{ICLR'26}$~\cite{lu2026spiking} & 2.25 & 4 & 92.28 & 89.59\\
  SEENN-I$^{NeurIPS'23}$~\cite{SEENN} & 2.25 & 2.7 & 92.18 & 88.95\\
  DT-SNN$^{DAC'23}$~\cite{10247869} & 2.25 & 2.9 & 92.34 & 89.63\\
  \hline
  \textbf{CATE} & 2.25 & 2.6 & \textbf{92.46} & \textbf{89.81}\\
  \bottomrule
 \end{tabular}
 }
 \end{threeparttable}
 \vskip -0.1in
 \caption{Results (\%) on the 3D ModelNet40 dataset.}
\label{tab:com_modelnet}
\vskip -0.28in
\end{table}

\vspace{-0.1in}
\subsection{CATE Mitigates Prediction Drift} 

To better understand how CATE improves performance by mitigating prediction drift, we analyzed the confidence evolution of the ImageNet samples shown in Fig.~\ref{fig:gain_samples}. The SNN is able to make correct predictions for these samples over the first few timesteps. However, its predictions ultimately shift toward the neighboring class over the full timestep, such as predicting "Husky" as "Siberian Husky". We attribute this to the fact that key information tends to be concentrated in earlier timesteps~\cite{kim2023exploring}. Subsequent timesteps contain a large amount of redundant information that can overwhelm critical semantic, causing prediction drift. CATE continuously evaluates the SNN's convergence status and immediately terminates computation upon convergence, thus avoiding the negative effects of later prediction drift.

\vspace{-0.1in}
\subsection{Sample Visualization}

Fig.~\ref{fig_vis_sample} shows ImageNet samples for which CATE exited inference at different timesteps. The samples in which CATE exits inference at timestep $T^\star = 1$ have clear contours, such as people and umbrellas. As $T^\star$ increases, the corresponding sample complexity gradually increases as well, indicating that the CATE can distinguish between complexities and adaptively adjust the timestep to improve efficiency. However, it is worth noting that CATE also assigns shorter timesteps to challenging samples once it determines that the prediction has converged. For example, when two types of dogs appear simultaneously in an image, this may cause confusion; in such cases, CATE will halt inference at $T^\star=2$ rather than continuing to accumulate predictions. This allows CATE to minimize the timesteps for both simple and difficult-to-distinguish samples, thus improving the overall inference efficiency of SNNs.

\vspace{-0.15in}
\section{Conclusion}

In this paper, we propose CATE to enhance the inference efficiency of foundational SNNs through temporal early exit. Building on the insight that temporal prediction consistency provides quantifiable stable convergence states, CATE evaluates exit conditions through a spatio-temporal joint metric. Further relaxing the constraint yields the convergence-aware dynamic threshold, establishing the CATE framework as a generalized, confidence-based early exit paradigm, with the fixed-confidence threshold strategy serving as one of its instances. We conducted extensive experiments on 1D, 2D, and 3D datasets across various foundational SNNs, demonstrating that CATE significantly reduces inference timestep and energy consumption while mitigating prediction drift to improve performance. We expect this work to provide valuable insights into unleashing the efficiency and performance potential of SNNs in a training-free manner.

\section*{Acknowledgments}
This work was supported by the National Natural Science Foundation of China under Grant No. 62676078 and the Sichuan Science and Technology Program under Grant 2024ZDZX0001.

\bibliography{aaai2027}


\newpage
\appendix
\section*{Description of the Supplementary Material}
This supplementary material includes the following:
\begin{itemize}
    \item Detailed proofs and analyses of the assumptions, propositions, theorems, and corollaries presented in this paper.
    \item The CATE early exit algorithm.
    \item Detailed experimental setup.
    \item More quantitative experimental results.
\end{itemize}

\section{Supplementary Proof and Analysis}
\label{app:theory}

Unless otherwise specified, all probabilities and expectations in the following analysis are conditional on a fixed input $x$. We suppress this conditioning for notational simplicity and use a fixed tie-breaking rule for the $\arg\max$ operation.

\subsection{Justification of Assumption 1}
\label{app:assump1}

\paragraph{Justification:}
For a fixed input $x$, Assumption~1 models the instantaneous readout as $o_t(x)=\mu(x)+\xi_t$. A bounded readout is natural when each timestep produces a finite vector of binary spikes and the readout weights are fixed and finite. A time-invariant conditional mean provides a simple model for repeated stimulation. For event streams, the expected readout may vary as new input events arrive.

Conditional independence plays two roles in Proposition~1. It makes the distribution of the next cumulative output depend on the past through $O_t(x)$, and it permits concentration of
the accumulated residuals. The concentration argument also extends to bounded martingale differences. In particular, if $\mathcal F_t=\sigma(\xi_1,\ldots,\xi_t)$ and $\mathbb E[\xi_t\mid\mathcal F_{t-1},x]=0$, then Azuma's inequality applied to each pairwise class difference gives the same exponential bound under the stationary-mean model. The Markov conclusion in Proposition~1 uses the conditional independence stated in Assumption~1.

For time-varying inputs, let $\mu_t(x)=\mathbb E[o_t(x)\mid x]$. Suppose that the residuals $o_t(x)-\mu_t(x)$ satisfy the bounded martingale-difference condition above and that $\bar\mu_t(x)=t^{-1}\sum_{u=1}^{t}\mu_u(x)$ converges to a vector $\mu_\infty(x)$ with a unique leading class and margin $\Delta_\infty>0$. For all sufficiently large $t$, the margin of this class in $\bar\mu_t(x)$ is at least $\Delta_\infty/2$. Applying the same concentration argument with this margin yields a summable bound on the probability of predicting a different class. Hence the predictions eventually stabilize almost surely.

\subsection{Justification of Assumption 2}
\label{app:assump2}

\begin{definition}[Prediction stabilization]
\label{def:absorb}
Let $c^\star=\arg\max_c\mu_c(x)$ denote the limiting prediction class. We define the stabilization event at timestep $t$ as
\begin{equation}
\mathrm{Abs}_t:=\{s_\tau=c^\star,\ \forall \tau\ge t\}.
\end{equation}

The corresponding stabilization time is
\begin{equation}
t^\star:=\inf\{t\ge 1:\mathrm{Abs}_t\},
\end{equation}
where $\inf\emptyset=\infty$. We denote its associated probability by $\pi_t:=P(\mathrm{Abs}_t)$ and its complementary event by $\overline{\mathrm{Abs}}_t$.

Prediction stabilization concerns the temporal persistence of the predicted class, which may 
differ from the ground-truth label.
\end{definition}

\paragraph{Interpretation of Assumption~2.}
Consider a run of $j$ identical predictions ending at timestep $u$. Among trajectories that are still transient at $u$, Assumption~2 bounds the conditional probability that the run continues for one more step by $p_{\mathrm{stay}}<1$. The same bound is assumed over the timesteps and run lengths considered in the analysis. A transient trajectory can retain its current label for several additional steps before changing, so eventual stabilization alone does not imply this bound. We therefore state transient persistence as a separate assumption. Theorem~1 uses it to bound the probability of a transient run of length $K$. CATE requires no estimate of $p_{\mathrm{stay}}$ during inference.

\subsection{Proof of Proposition~\ref{prop:amc}}
\label{app:amc}

\begin{proof}
Throughout the proof, we fix the input $x$ and suppress the conditioning on $x$ for notational 
simplicity.

\emph{(i) Markov property of the cumulative output.}
The cumulative output satisfies the recursion
\begin{equation}
\label{eq:output_recursion}
O_{t+1}(x)=
\frac{t}{t+1}O_t(x)
+\frac{1}{t+1}o_{t+1}(x).
\end{equation}

Under Assumption~\ref{ass:increments}, the incoming output $o_{t+1}(x)$ is independent of the preceding outputs given $x$. Since $O_{t+1}(x)$ is a deterministic function of $O_t(x)$ and $o_{t+1}(x)$, we have
\begin{equation}
\begin{aligned}
&P(O_{t+1}\in B\mid O_t,\ldots,O_1)\\
&\quad=P(O_{t+1}\in B\mid O_t)
\end{aligned}
\end{equation}
for any measurable set $B\subseteq\mathbb{R}^C$. Thus, $\{O_t(x)\}$ forms a time-inhomogeneous 
Markov process.

Furthermore, since $s_{t+1}$ is a deterministic function of $O_{t+1}(x)$, it follows that
\begin{equation}
\begin{aligned}
&P(s_{t+1}=c\mid O_t,s_t,\ldots,s_1)\\
&\quad=P(s_{t+1}=c\mid O_t).
\end{aligned}
\end{equation}
This establishes the conditional independence of the next prediction from the preceding prediction history given the current cumulative output.

\emph{(ii) Exponential concentration.}
By Assumption~\ref{ass:increments},
\begin{equation}
O_t(x)=\boldsymbol{\mu}(x)
+\frac{1}{t}\sum_{\tau=1}^{t}\boldsymbol{\xi}_\tau.
\end{equation}

Let $c^\star=\arg\max_c\mu_c(x)$ denote the unique maximizer of the conditional mean, with margin
\begin{equation}
\Delta=
\mu_{c^\star}(x)
-\max_{c\ne c^\star}\mu_c(x)>0.
\end{equation}

For any competing class $c\ne c^\star$, define
\begin{equation}
X_\tau^{(c)}
=(\boldsymbol{\xi}_\tau)_c
-(\boldsymbol{\xi}_\tau)_{c^\star}.
\end{equation}

The random variables $X_\tau^{(c)}$ are independent, zero-mean, and bounded in $[-2M,2M]$ under the conditional distribution given $x$. Therefore,
\begin{equation}
\begin{aligned}
&P\left((O_t)_c\ge (O_t)_{c^\star}\right)\\
&=P\left(
\frac{1}{t}\sum_{\tau=1}^{t}X_\tau^{(c)}
\ge \mu_{c^\star}-\mu_c
\right)\\
&\le P\left(
\frac{1}{t}\sum_{\tau=1}^{t}X_\tau^{(c)}
\ge \Delta
\right)\\
&\le \exp\left(-\frac{t\Delta^2}{8M^2}\right),
\end{aligned}
\end{equation}
where the last inequality follows from Hoeffding's inequality.

Applying a union bound over all $C-1$ competing classes yields
\begin{equation}
\begin{aligned}
P(s_t\ne c^\star)
&\le \sum_{c\ne c^\star}
P\left((O_t)_c\ge (O_t)_{c^\star}\right)\\
&\le (C-1)\exp(-\kappa t\Delta^2),
\end{aligned}
\end{equation}
where $\kappa=1/(8M^2)$.

\emph{(iii) Almost-sure prediction stability.} Since $\Delta>0$, the exponential concentration bound  implies
\begin{equation}
\begin{aligned}
\sum_{t=1}^{\infty}P(s_t\ne c^\star)
&\le (C-1)\sum_{t=1}^{\infty}
\exp(-\kappa t\Delta^2)\\
&<\infty.
\end{aligned}
\end{equation}

By the first Borel--Cantelli lemma,
\begin{equation}
P(s_t\ne c^\star\ \text{infinitely often})=0.
\end{equation}

Consequently, there almost surely exists a finite random timestep $t^\star$ such that
\begin{equation}
s_t=c^\star,\qquad \forall t\ge t^\star.
\end{equation}

This establishes the almost-sure stabilization of the prediction sequence.
\end{proof}

\begin{remark}[Stabilization probability and sample-dependent convergence]
\label{rem:role}
Proposition~\ref{prop:amc} characterizes the concentration of predictions at an individual 
timestep. We further establish a time-uniform bound on the probability of prediction  stabilization.

For any competing class $c\ne c^\star$, define
\begin{equation}
S_n^{(c)}
=\sum_{\tau=1}^{n}X_\tau^{(c)},
\end{equation}
where
$X_\tau^{(c)}
=(\boldsymbol{\xi}_\tau)_c
-(\boldsymbol{\xi}_\tau)_{c^\star}$.

Let $\mathcal{F}_n=
\sigma(\boldsymbol{\xi}_1,\ldots,
\boldsymbol{\xi}_n)$.
By Hoeffding's lemma and Assumption~\ref{ass:increments},
\begin{equation}
\mathbb{E}\left[
e^{\lambda X_n^{(c)}}
\mid\mathcal{F}_{n-1}
\right]
\le e^{2\lambda^2M^2}
\end{equation}
for any $\lambda>0$.

Consequently,
\begin{equation}
Z_n^{(c)}
=
\exp\left(
\lambda S_n^{(c)}
-2\lambda^2M^2n
\right)
\end{equation}
is a nonnegative supermartingale with
$Z_0^{(c)}=1$.

If there exists a timestep $n\ge t$ such that $(O_n)_c\ge (O_n)_{c^\star}$, then
$S_n^{(c)}\ge n\Delta$. Choosing $\lambda=\Delta/(4M^2)$ gives
\begin{equation}
\begin{aligned}
Z_n^{(c)}
&\ge
\exp\left(\frac{n\Delta^2}{8M^2}\right)\\
&\ge
\exp\left(\frac{t\Delta^2}{8M^2}\right).
\end{aligned}
\end{equation}

Applying Ville's inequality~\cite{howard2020time},
we obtain
\begin{equation}
\begin{aligned}
&P\left(
\exists n\ge t:
(O_n)_c\ge (O_n)_{c^\star}
\right)\\
&\le
P\left(
\sup_{n\ge 0}Z_n^{(c)}
\ge e^{\kappa t\Delta^2}
\right)\\
&\le e^{-\kappa t\Delta^2},
\end{aligned}
\end{equation}
where $\kappa=1/(8M^2)$.

A union bound over all competing classes yields
\begin{equation}
\label{eq:uniform_stability}
\begin{aligned}
1-\pi_t
&=P\left(\exists n\ge t:s_n\ne c^\star\right)\\
&\le (C-1)e^{-\kappa t\Delta^2}.
\end{aligned}
\end{equation}

Therefore,
\begin{equation}
\label{eq:absorption_prior}
\pi_t\ge
1-(C-1)e^{-\kappa t\Delta^2}.
\end{equation}

Since $\mathrm{Abs}_t\subseteq\mathrm{Abs}_{t+1}$, the stabilization probability $\pi_t$ increases monotonically to one.

Furthermore, the dependence of the bound on $\Delta$ characterizes the sample-dependent nature 
of prediction convergence. Samples with larger classification margins admit tighter stabilization bounds at earlier timesteps, motivating adaptive early exit for individual samples.
\end{remark}

\subsection{Proof of Proposition~\ref{prop:irrev}}
\label{app:irrev}

\begin{proof}
By Definition~\ref{def:absorb}, the event $\mathrm{Abs}_{t-K+1}$ implies that
\begin{equation}
s_\tau=c^\star,
\qquad \forall \tau\ge t-K+1.
\end{equation}

In particular,
\begin{equation}
s_{t-K+1}=\cdots=s_t=c^\star.
\end{equation}

Thus, $\mathrm{Abs}_{t-K+1}\subseteq\mathrm{Con}_K(t)$, which establishes the result.
\end{proof}

\subsection{Proof of Theorem~\ref{thm:kstep}}
\label{app:thm1}

\begin{proof}
Let $r=t-K+1$ and define
\begin{equation}
B_j=
\mathrm{Con}_j(r+j-1)
\cap\overline{\mathrm{Abs}}_{r+j-1},
\end{equation}
for $j=1,\ldots,K$.

Since $\mathrm{Con}_1(r)$ always holds, we have
\begin{equation}
P(B_1)=1-\pi_r.
\end{equation}

For $j=1,\ldots,K-1$, let $u=r+j-1$.
The monotonicity of the stabilization events implies
\begin{equation}
B_{j+1}\subseteq
B_j\cap\{s_{u+1}=s_u\}.
\end{equation}

Therefore, by Assumption~\ref{ass:pstay},
\begin{equation}
\begin{aligned}
P(B_{j+1})
&\le P(B_j)
P(s_{u+1}=s_u\mid B_j)\\
&\le p_{\mathrm{stay}}P(B_j),
\end{aligned}
\end{equation}
with the inequality holding trivially when
$P(B_j)=0$.

Applying this inequality recursively yields
\begin{equation}
\begin{aligned}
&P\left(\mathrm{Con}_K(t)
\cap\overline{\mathrm{Abs}}_t\right)\\
&=P(B_K)\\
&\le (1-\pi_r)p_{\mathrm{stay}}^{K-1}.
\end{aligned}
\end{equation}

Moreover, by the definition of stabilization,
\begin{equation}
\mathrm{Con}_K(t)\cap\mathrm{Abs}_t
=\mathrm{Abs}_r.
\end{equation}

Consequently,
\begin{equation}
\begin{aligned}
&P\left(\mathrm{Abs}_t\mid\mathrm{Con}_K(t)\right)\\
&=\frac{\pi_r}{\pi_r+P(B_K)}\\
&\ge
\frac{\pi_r}
{\pi_r+(1-\pi_r)p_{\mathrm{stay}}^{K-1}}.
\end{aligned}
\end{equation}
\end{proof}

\subsection{Proof of Theorem~\ref{thm:approx}}
\label{app:approx}

\begin{proof}
By Definition~\ref{def:absorb}, all predictions from timestep $t^\star$ onward are identical.
Therefore, if $t^\star+K-1\le T$, a consistent window of length $K$ is guaranteed to occur by 
timestep $t^\star+K-1$.

Since the exit time is capped at $T$, we obtain
\begin{equation}
\hat T_K^\star
\le \min\{T,t^\star+K-1\}.
\end{equation}

A consistent prediction window may also occur before stabilization, in which case $\hat T_K^\star<t^\star$ is possible.

If $t^\star\le T$ and no such premature window occurs, then $\hat T_K^\star\ge t^\star$.
Combining the two inequalities establishes the conditional delay bound.
\end{proof}

Let $t^\ast=\min\{t:\mathrm{Abs}_t\}$ (a.s.\ finite by Proposition~\ref{prop:amc}) be the true convergence time and $\hat T^\ast_K=\min\{t\ge K:\mathrm{Con}_K(t)\}$ the consistency-based exit time.

\begin{proposition}[Coverage with bounded detection lag]
\label{prop:coverage}
Under Proposition~\ref{prop:irrev}, if a sample is absorbed at $t^\ast$, then $\mathrm{Con}_K(t)$ holds for every $t\ge t^\ast+K-1$; consequently, and deterministically, $\hat T^\ast_K\le t^\ast+K-1$.
\end{proposition}

\begin{proof}
By Proposition~\ref{prop:irrev}, absorption at $t^\ast$ implies $s_\tau=c^\star$ for all $\tau\ge t^\ast$. Hence for any $t\ge t^\ast+K-1$ the window $\{s_{t-K+1},\dots,s_t\}\subseteq[t^\ast,t]$ is constant, so $\mathrm{Con}_K(t)$ holds. Taking the smallest such $t$ gives $\hat T^\ast_K\le t^\ast+K-1$.
\end{proof}

\subsection{Proof of Corollary~\ref{cor:control}}

\begin{proof}
Fix $r$ and set $t=r+K-1$. Write $q=(1-\pi_r)p_{\mathrm{stay}}^{K-1}$. By Theorem~1,
\[
\Pr\!\left(\overline{\mathrm{Abs}}_t
      \mid \mathrm{Con}_K(t)\right)
\le \frac{q}{\pi_r+q}
\le \frac{1-\pi_r}{\pi_r}\,p_{\mathrm{stay}}^{K-1}.
\]
Since $0<p_{\mathrm{stay}}<1$, the stated condition on $K$ implies
\[
p_{\mathrm{stay}}^{K-1}
\le \frac{\pi_r\epsilon}{1-\pi_r}.
\]
Substitution yields the desired bound.
\end{proof}

\begin{remark}[Consistency length and detection delay]
For a fixed window start, Theorem~1 bounds the probability
of remaining transient after observing $K$ consistent
predictions. The bound decreases with $K$. Theorem~2 gives
the complementary timing result: once stabilization occurs,
a full window of $K$ stable predictions is available within
$K-1$ additional steps, provided that the horizon permits.
These results motivate the use of temporal consistency in CATE.
Corollary~2 addresses disagreement with the full-horizon
prediction under an adaptive exit policy.
\end{remark}

\subsection{Proof of Corollary~2}
\begin{corollary}[Prediction disagreement under adaptive early exit]
\label{cor:adaptive_exit}
Under Assumption~\ref{ass:increments} and the positive-margin condition of Proposition~\ref{prop:amc}, let $\tau\le T$ denote the exit time of an adaptive early exit policy. For any deterministic timestep $1\le m\le T$,
\begin{equation}
\label{eq:adaptive_error}
\begin{aligned}
P(s_\tau\ne s_T)
\le{}&P(\tau<m)\\
&+(C-1)e^{-\kappa m\Delta^2}.
\end{aligned}
\end{equation}
\end{corollary}

\begin{proof}
On the event $\{\tau\ge m\}\cap\mathrm{Abs}_m$, both $s_\tau$ and $s_T$ equal $c^\star$. Hence,
\begin{equation}
\{s_\tau\ne s_T\}
\subseteq
\{\tau<m\}\cup\overline{\mathrm{Abs}}_m.
\end{equation}

By the union bound and Eq.~\eqref{eq:uniform_stability},
\begin{equation}
\begin{aligned}
P(s_\tau\ne s_T)
&\le P(\tau<m)+1-\pi_m\\
&\le P(\tau<m)
+(C-1)e^{-\kappa m\Delta^2}.
\end{aligned}
\end{equation}
\end{proof}

\newpage
\section{CATE Early Exit Framework}
Algorithm~\ref{alg:CATE} summarizes the CATE inference framework.

\begin{algorithm}[h]
\caption{CATE early exit framework for SNNs}
\label{alg:CATE}
\textbf{Input}: Trained SNN $f(\cdot)$, total timesteps $T$, sample $x$\\
\textbf{Output}: SNN output $O_{T^\star}(x)$
\begin{algorithmic}[1] 
\FOR{$1 \le t \le T$}
\STATE Forward propagation $O_t(x)=\frac{1}{t}\sum_{t'=1}^to_{t'}(x)$
\STATE Calculate the confidence $p_t =\text{max}(\text{softmax}(O_{t}))$
\STATE Calculate the consistency counter $c_t \gets$ Eq.~(\ref{eq5})
\STATE Update the reference confidence threshold $\theta_t \gets$ Eq.~(\ref{eq:thetat})
\STATE Update the convergence-aware dynamic threshold $\tilde{\theta}_{c_t} \gets$ Eq.~(\ref{eq11})
\IF {$p_t \ge \tilde{\theta}_{c_t}$} 
\STATE $O_{T^\star}(x)=O_{t}(x)$ // Early exit
\STATE \textbf{return} $O_{T^\star}(x)$
\ENDIF
\ENDFOR
\STATE \textbf{return} $O_{T}(x)$
\end{algorithmic}
\end{algorithm}

\section{Experimental Details}
\label{detail}
We conducted experiments on an Ubuntu 20.04.5 system equipped with an NVIDIA 4090 GPU, covering 1D, 2D, and 3D benchmark datasets. The main experiments were conducted using typical 2D datasets, including the neuromorphic datasets CIFAR10-DVS~\cite{CIFAR10-DVS} and DVS-Gesture~\cite{DVS-Gesture}, as well as the large-scale static dataset ImageNet. Additional experiments were conducted on the 1D neuromorphic speech recognition dataset SHD~\cite{SHD} and the 3D point cloud recognition dataset ModelNet~\cite{Wu_2015_CVPR}.

On the CIFAR10-DVS dataset, we used the VGGSNN~\cite{StableSpike,MELIF} and QKFormer~\cite{QKFormer} architectures. First, we trained a standard VGGSNN architecture using LIF neurons based on \cite{MELIF}’s open-source code. Then, we conducted a temporal early exit experiment on it. For the QKFormer architecture, we trained a baseline model based on its original open-source code. For the DVS-Gesture dataset, we adopted the QKFormer architecture, and the baseline model was also trained using the original open-source code.

For the ImageNet dataset, we conducted experiments based on the MaxFormer~\cite{MaxFormer} architecture and used its officially released pre-trained models as baselines. For the SHD dataset and the ModelNet40 dataset, we used the SpikCommander~\cite{Spikcommander} architecture and the SDT~\cite{lu2026spiking} architecture, respectively, to train baseline models based on their open-source code and then performed early exit.

The proposed method has four hyperparameters: $\theta_0$, $K$, $\rho$, and $\beta$. The corresponding hyperparameter settings for the results reported in the main paper are shown in Table~\ref{tab:hyperparameter_settings}.

SEENN~\cite{SEENN} and DT-SNN~\cite{10247869} are reproduced as exit policies on the same pretrained checkpoint and backbone as CATE, with the same full $T$, preprocessing, and temporal binning. Thus, our results compare exit policies under matched conditions. When implementing SEENN-II~\cite{SEENN}, we reproduced the results under the matching conditions described in its original paper. It should be noted that although the Dynamic Confidence~\cite{Li_2023_ICCV} method also targets early termination in SNNs, it is based on the conversion and calibration from ANNs to SNNs, whereas this study focuses on pre-trained SNNs; this makes that method incomparable to the proposed method.

\begin{table}[!t]
 \centering
 \begin{threeparttable}
 \scalebox{0.76}{
 \begin{tabular}{lcccccc}
  \toprule
  Dataset & Architecture  & $\theta_0$ & $K$ & $\rho$ & $\beta$ & Full $T$\\
  \midrule
  CIFAR10-DVS & VGGSNN & 0.999 & 4 & 0.95 & 0.3 & 10\\
  CIFAR10-DVS & QKFormer & 0.99 & 2 & 0.95 & 0.05 & 16\\
  DVS-Gesture & QKFormer & 0.9 & 3 & 1.0 & 0.1 & 16\\
  ImageNet & Max-Former-768 & 0.5 & 3 & 0.8 & 0.2 & 4\\
  ImageNet & Max-Former-384 & 0.9 & 3 & 0.8 & 0.3 & 4\\
  SHD & SpikCommander & 0.99 & 3 & 0.9 & 0.05 & 100\\
  ModelNet-40 & SDT & 0.45 & 2 & 0.65 & 0.01 & 4\\
  \bottomrule
 \end{tabular}
 }
 \end{threeparttable}
 \caption{Parameter settings across datasets and architectures.}
\label{tab:hyperparameter_settings}
\end{table}

\begin{table}[!t]
 \centering
\tabcolsep=0.06\columnwidth
 \begin{threeparttable}
 \scalebox{0.8}{
 \begin{tabular}{cccc|cc}
  \toprule
  $\theta_0$ & $K$ & $\rho$ & $\beta$ & $T^\star$ & Acc. (\%)\\
  \midrule
 0.999 & 4 & 0.95 & 0.1 & 4.25 & 86.6\\
 0.999 & 4 & 0.95 & 0.2 & 3.66 & 86.7\\
 0.999 & 4 & 0.95 & 0.3 & 3.24 & 86.8\\
 0.999 & 4 & 0.95 & 0.4 & 2.89 & 86.3\\
 0.999 & 4 & 0.95 & 0.5 & 2.61 & 86.1\\
 0.999 & 4 & 0.95 & 0.6 & 2.45 & 86.0\\
 0.999 & 4 & 0.95 & 0.7 & 2.33 & 86.2\\
 0.999 & 4 & 0.95 & 0.8 & 2.24 & 85.8\\
 0.999 & 4 & 0.95 & 0.9 & 2.16 & 85.6\\
\hline
 0.999 & 4 & 1.00 & 0.3 & 3.76 & 86.7\\
0.999 & 4 & 0.99 & 0.3 & 3.52 & 86.7\\
0.999 & 4 & 0.95 & 0.3 & 3.24 & 86.8\\
 0.999 & 4 & 0.90 & 0.3 & 3.06 & 86.5\\
 0.999 & 4 & 0.80 & 0.3 & 2.90 & 86.2\\
 0.999 & 4 & 0.70 & 0.3 & 2.85 & 86.1\\
 0.999 & 4 & 0.60 & 0.3 & 2.84 & 86.1\\
 0.999 & 4 & 0.50 & 0.3 & 2.83 & 86.2\\
 0.999 & 4 & 0.40 & 0.3 & 2.83 & 86.2\\
 0.999 & 4 & 0.30 & 0.3 & 2.83 & 86.2\\
 0.999 & 4 & 0.20 & 0.3 & 2.83 & 86.2\\

 \hline
0.999 & 2 & 0.95 & 0.3 & 2.71 & 86.5\\
 0.999 & 3 & 0.95 & 0.3 & 3.02 & 86.6\\
 0.999 & 4 & 0.95 & 0.3 & 3.24 & 86.8\\
 0.999 & 5 & 0.95 & 0.3 & 3.39 & 86.8\\

 \hline
 0.500 & 4 & 0.95 & 0.3 & 1.18 & 80.0 \\
 0.600 & 4 & 0.95 & 0.3 & 1.35 & 82.1 \\
  0.650 & 4 & 0.95 & 0.3 & 1.44 & 82.5 \\
  0.700 & 4 & 0.95 & 0.3 & 1.52 & 83.5\\
 0.750 & 4 & 0.95 & 0.3 & 1.62 & 83.5\\
 0.800 & 4 & 0.95 & 0.3 & 1.75 & 84.3\\
 0.850 & 4 & 0.95 & 0.3 & 1.92 & 85.2\\
 0.900 & 4 & 0.95 & 0.3 & 2.20 & 86.3\\
 0.950 &4 & 0.95 & 0.3 & 2.51 & 86.3\\
 0.990 & 4 & 0.95 & 0.3 & 2.90 & 86.5\\
 0.995 & 4 & 0.95 & 0.3 & 3.02 & 86.7\\
 0.999 & 4 & 0.95 & 0.3 & 3.24 & 86.8\\
 
  \bottomrule
 \end{tabular}
 }
 \end{threeparttable}
 \caption{Quantitative results for CATE with the VGGSNN architecture on the CIFAR10-DVS dataset under different hyperparameter settings.}
\label{tab:hyperparameters}
\end{table}

\begin{table*}[!t]
 \centering
\tabcolsep=0.06\columnwidth
 \begin{threeparttable}
 \scalebox{0.8}{
 \begin{tabular}{cccccc}
  \toprule
  Method & $T_{avg}$ & Total time (s) & Decision time (s/sample) & Throughput (samples/s) & Acc. (\%)\\
  \midrule
 Vanilla & 10.00 & 32.59 & - & 30.68 & 86.6 \\
 \textbf{CATE} & 3.24 & 10.79 & 0.002 & 92.69 & 86.8 \\
  \bottomrule
 \end{tabular}
 }
 \end{threeparttable}
 \caption{Comparison results for streaming inference on the RTX 4090.}
\label{tab:com_speed}
\end{table*}

\section{Quantitative Results Across Hyperparameters}
\label{hyperparameter}

Table~\ref{tab:hyperparameters} shows the quantitative results of hyperparameter tuning for CATE on CIFAR10-DVS. The baseline parameters were set to ${0.999, 4, 0.95, 0.3}$ and were varied one at a time while the others were kept constant. The results confirm once again that the proposed CATE is sensitive to changes in $\theta_0$ while remaining robust to other parameters. Therefore, when applying CATE in different scenarios, the value of $\theta_0$ can be adjusted appropriately based on efficiency and performance constraints, eliminating the need for cumbersome adjustments to all parameters. The recommended initial confidence threshold decreases as the dataset becomes more difficult. For simple datasets, this value should be greater than 0.9, while for complex datasets, it should be less than 0.5.

Additionally, Tables~\ref{tab:hyperparameters_fixedconf} and~\ref{tab:hyperparameters_fixedentropy} illustrate the quantitative impact of the change threshold on early exit methods based on fixed confidence and entropy thresholds, respectively.

\begin{table}[!t]
 \centering
\tabcolsep=0.06\columnwidth
 \begin{threeparttable}
 \scalebox{0.8}{
 \begin{tabular}{ccc}
  \toprule
  Threshold & $T^\star$ & Acc. (\%)\\
  \midrule
 0.999 & 6.65 & 86.6\\
  0.995 & 5.57 & 86.5\\
 0.990 & 5.05 & 86.1\\
  0.950 & 3.79 & 86.1\\
   0.900 & 3.17 & 86.1\\
    0.850 & 2.68 & 85.5\\
 0.800 & 2.32 & 84.7\\
  0.750 & 2.01 & 83.7\\
   0.700 & 1.80 & 83.6\\
    0.600 & 1.49 & 82.2\\
     0.500 & 1.19 & 80.0\\
      0.400 & 1.06 & 76.7\\
  \bottomrule
 \end{tabular}
 }
 \end{threeparttable}
 \caption{Quantitative results of the fixed confidence threshold early exit method with the VGGSNN architecture on CIFAR10-DVS.}
\label{tab:hyperparameters_fixedconf}
\end{table}

\begin{table}[!t]
 \centering
\tabcolsep=0.06\columnwidth
 \begin{threeparttable}
 \scalebox{0.8}{
 \begin{tabular}{ccc}
  \toprule
  Threshold & $T^\star$ & Acc. (\%)\\
  \midrule
  0.900 & 1.00 & 75.7\\
 0.800 & 1.00 & 75.7\\
   0.700 & 1.06 & 76.7\\
    0.600 & 1.19 & 78.4\\
    0.400 & 1.76 & 82.7\\
    0.300 & 2.28 & 84.2\\
    0.200 & 3.04 & 86.0\\
    0.150 & 3.39 & 86.1\\
    0.100 & 3.92 & 86.3\\
    0.050 & 4.45 & 86.3\\
    0.025 & 5.17 & 86.4\\
    0.010 & 5.97 & 86.6\\
  \bottomrule
 \end{tabular}
 }
 \end{threeparttable}
 \caption{Quantitative results of the fixed entropy threshold early exit method with the VGGSNN architecture on CIFAR10-DVS.}
\label{tab:hyperparameters_fixedentropy}
\end{table}

\begin{table}[!t]
 \centering
\tabcolsep=0.1\columnwidth
 \begin{threeparttable}
 \scalebox{0.9}{
 \begin{tabular}{ccc}
  \toprule
  & $T_{avg}$ & Acc. (\%)\\
  \midrule
 $K=4$ & 4.41 & 86.2 \\
 $K=3$ & 3.32 & 86.1 \\
 \textbf{CATE} & 3.24 & 86.8 \\
  \bottomrule
 \end{tabular}
 }
 \end{threeparttable}
 \caption{Comparison of CATE and temporal patience on CIFAR10-DVS using VGGSNN.}
\label{tab:com_patience}
\end{table}

\section{Comparison of Inference Speeds}
To validate the efficiency advantages of CATE further, we evaluated the inference speeds of CATE and the vanilla SNN by performing streaming inference on an RTX 4090 with a batch size of 1. Table~\ref{tab:com_speed} further demonstrates the advantages that CATE offers in terms of inference efficiency.

\section{Comparison with the Temporal Patience Baseline}

Table~\ref{tab:com_patience} shows the comparison between the proposed CATE and the temporal patience baseline on the CIFAR10-DVS dataset. For $K = 3$ and $K = 4$, the temporal patience baseline achieved accuracies of 86.1\% and 86.2\%, respectively. In contrast, the proposed CATE consistently demonstrated fewer inference time steps and higher accuracy.

\section{Additional Analysis and Remarks}

It should be noted that Eqs.~(\ref{eq10}) to (\ref{eq:thetat}) are derived by relaxing the hard constraint of K-step consistency. This balances efficiency and performance and does not indicate inconsistency between theory and results.

In addition, convergence refers to the stability of the SNN’s predictions rather than their absolute correctness. Therefore, exiting before convergence does not guarantee improved accuracy. While it may prevent harmful late-stage drift, it may also miss beneficial corrections. We investigated the prediction distributions on the CIFAR10-DVS and SHD datasets, where late drift was mitigated in 3/4 and 2/3 of cases, respectively.

\end{document}